%% file: manuscript.tex
\documentclass[10pt,twocolumn]{article}
\usepackage[letterpaper,margin=0.75in,columnsep=0.25in]{geometry}
\usepackage[T1]{fontenc}
\usepackage{cite,amsmath,amssymb,amsfonts,graphicx}
\usepackage{newtxtext,newtxmath}
\usepackage{multirow,booktabs,siunitx,microtype}
\usepackage[labelfont=bf,labelsep=period,font=small]{caption}
\usepackage[hidelinks]{hyperref}
\input{orcid_link}
\hypersetup{pdfauthor={Christopher Hahne},pdftitle={BeamLearner: Learnable apodization and super-resolution for delay-and-sum beamforming}}
\newcommand{\myboldcommand}[1]{{\bfseries #1}}
\newcommand{\beamlearnerrepo}{\href{https://github.com/hahnec/beamlearner/}{\texttt{github.com/hahnec/beamlearner}}}

\IfFileExists{generated/macros.tex}{

\input{generated/macros.tex}}{}
\IfFileExists{generated/journal_macros.tex}{

\input{generated/journal_macros.tex}}{}
\title{\bfseries BeamLearner: Learnable apodization and super-resolution for delay-and-sum beamforming}
\author{Christopher Hahne$^{\textsuperscript{\orcidicon{0000-0003-2786-9905}}}$
        \thanks{Christopher Hahne was with Artificial Intelligence in Medical Imaging, ARTORG Center, University of Bern, Switzerland. He is now with the Department for BioMedical Research (DBMR), University of Bern, 3010 Bern, Switzerland (e-mail: \href{mailto:christopher.hahne@unibe.ch}{christopher.hahne@unibe.ch}).}}
\date{}
\makeatletter
\g@addto@macro\@thanks{\protect\footnotetext[0]{This work was supported in part by the Hasler Foundation under project number 22027.}}
\g@addto@macro\@maketitle{%
  \centering
  \includegraphics[width=.74\linewidth]{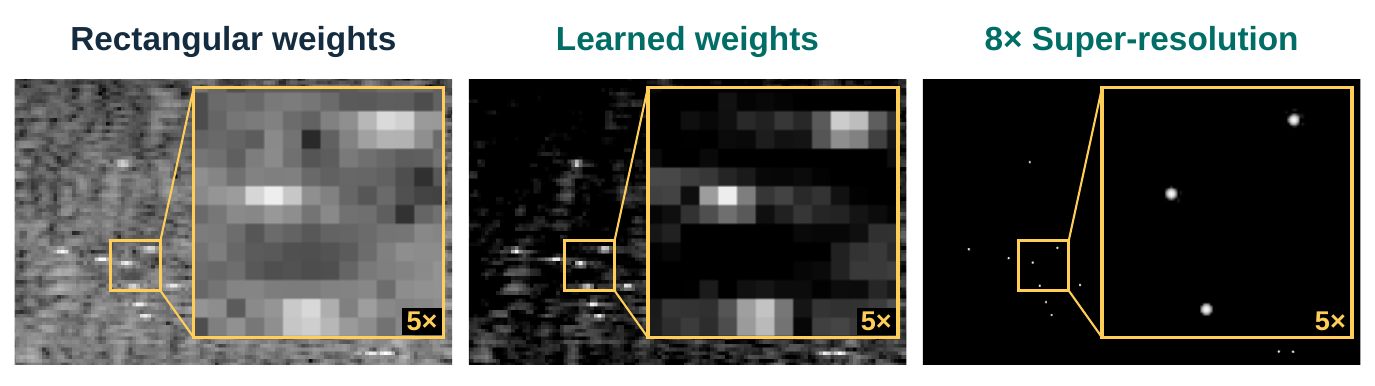}\par\medskip
  \begin{minipage}{.94\linewidth}
  \small\textbf{Abstract.} This study examines when learned receive apodization improves microbubble localization and B-mode image reconstruction.
BeamLearner is a differentiable delay-and-sum beamformer that uses delayed channel signals to predict how much each receive element contributes to each pixel.
In ultrasound localization microscopy, microbubble positions alone suffice to train the beamformer and a super-resolution localizer jointly.
In clean simulations with the full array and equal receive weights, replacing radial symmetry with the learned localizer raised the Jaccard index for microbubble detection from \dasRadialJacc\% to 88.0\%.
Learning the weights increased the index to 88.6\%.
Learned apodization had a larger effect under clutter.
With clutter augmentation during training and \SI{-1}{dB} simulated clutter at test time, the Jaccard index rose from \clAaugOne\% with equal weights to \clGaugOne\% with learned weights.
For matched microbubbles, learned apodization also reduced the root mean square localization error by \clRmseRedGAaugOne\%.
With the same training protocol, the relative error reduction on clean frames grew from \dgRmseRedFullClean\% with 128 receive elements to \dgRmseRedFourClean\% with 32.
In one rat brain recording, a variant trained with auxiliary image supervision yielded more tracks than the model with equal weights.
Fixing the sum of the weights at each pixel separated the effects of relative weighting and local gain.
In B-mode imaging across eight sites, local gain adjustment accounted for nearly all of the reduction in reconstruction error.
At \SI{-1}{dB} clutter, learned weights retained \gnShareROne\% of the reduction in microbubble localization error even at fixed gain.
  \par\medskip\textbf{Keywords.} Apodization, beamforming, deep learning, plane-wave imaging, ultrasound localization microscopy.
  \end{minipage}\par\bigskip
}
\makeatother
\begin{document}
\maketitle
\section{Introduction}
\label{sec:intro}
Delay-and-sum (DAS) beamforming is widely used in ultrasound imaging, particularly in ultrafast plane-wave imaging~\cite{montaldo2009coherent,perrot2021das}. To form each pixel, the beamformer aligns the echoes received by the transducer elements according to their expected travel times and sums the aligned signals. The weight assigned to each element before summation determines its contribution to the pixel. Choosing these weights is called \emph{receive apodization}.

Fixed windows such as Tukey and Hann suppress side lobes at the cost of a wider main lobe. Constrained optimization can tailor the weights to a desired point spread function~\cite{guenther2007optimal}. Data-adaptive methods use the received signals to adjust the weights through minimum variance beamforming~\cite{synnevag2005mv} or coherence weighting~\cite{hollman1999cf}. Neural networks can also learn to predict the weights directly from the delayed channel data~\cite{luijten2020able,chen2021apodnet}.

When a beamformed image serves as input to a measurement, the accuracy of that measurement offers a criterion for choosing the weights. In ultrasound localization microscopy (ULM), for example, the positions of individual microbubbles (MBs) are accumulated over successive frames to map the microvasculature beyond the diffraction limit~\cite{errico2015ultrafast,couture2018ulm}. Most ULM pipelines use DAS with fixed weights before detecting MBs with classical estimators~\cite{heiles2022pala} or deep networks~\cite{liu2020deep,vansloun2021deepulm}. Other methods estimate MB positions directly from radio-frequency~(RF) wavefronts~\cite{rfulm,hahne2023geometric,hahne2023ius}, suggesting that fixed-weight summation may discard information useful for localization. Can a DAS beamformer learn receive weights from localization errors alone, and under what conditions do these weights improve MB detection and positional accuracy?

A preliminary version of this work~\cite{hahne2024bvm} introduced a differentiable DAS pipeline that integrates learned receive apodization and super-resolution MB localization. Gradients from the localization loss propagate through the beamformer, allowing both networks to be trained jointly. The preliminary study used a single training run on one \emph{in silico} dataset and assessed transfer to \emph{in vivo} rat brain data only qualitatively. Its matching rule allowed multiple detections per reference MB, whereas the PALA benchmark~\cite{heiles2022pala} requires one-to-one pairing. The experiments did not fully isolate the contributions of receive apodization, emission fusion and super-resolution or establish whether learning the aperture required auxiliary image supervision. It also remained unclear whether learned apodization would improve localization under clutter or with sparse receive arrays.

The first experiment compares a classical and a learned localizer on the same rectangular aperture, where all active elements have equal weight. The second experiment tests learned receive weights while keeping the localizer architecture and emission averaging fixed. Tests with simulated clutter and fewer receive channels reveal when weighting matters most. A rat brain recording serves as a transfer test for tracking with models trained in simulation.

Learning the weights can change both the relative contributions of the elements and the overall gain at each pixel. Fixing the sum of the weights separates these effects. The same constraint applies in a second experiment on single-plane-wave B-mode reconstruction across eight sites. This comparison asks whether the same mechanism improves both localization and image fidelity.

\begin{figure*}[!t]
    \centering
    \includegraphics[width=\linewidth]{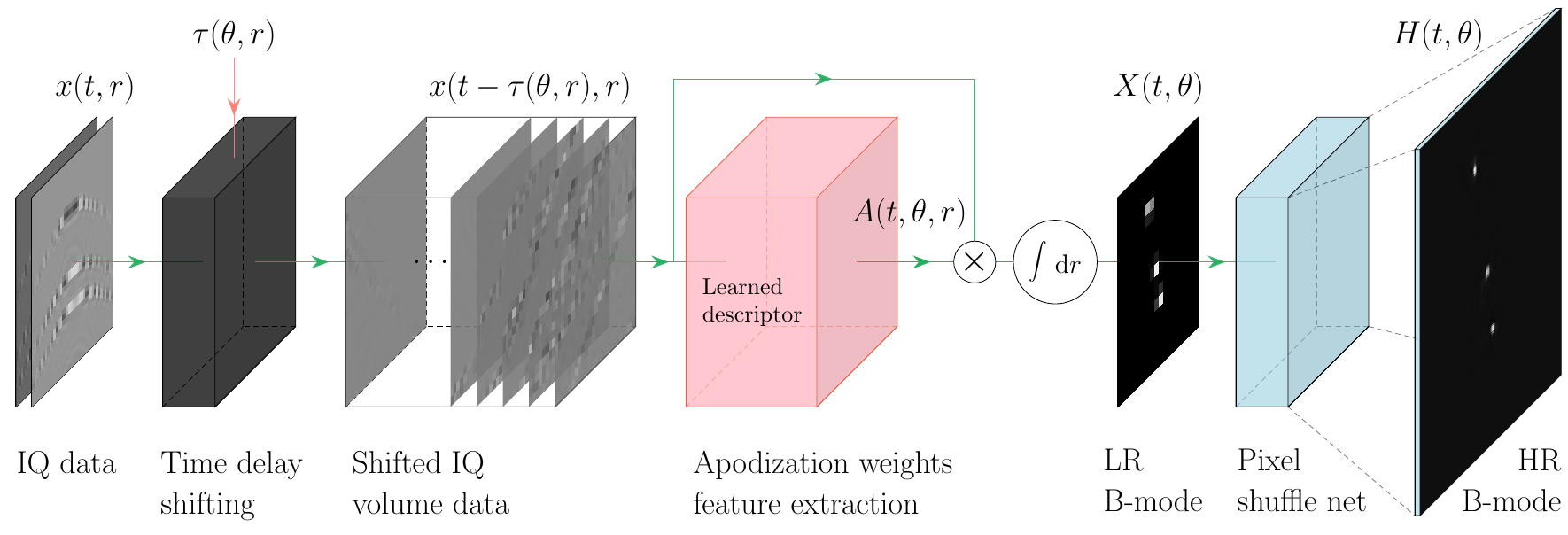}
    \caption{\textbf{How microbubble positions guide beamforming.} For one emission, fixed delays align the echoes. Learned weights $A$ scale each receive channel before summation. The localizer converts the low-resolution (LR) image into a high-resolution (HR) bubble score map. Errors in this map update both networks. Supervision of the intermediate image is optional. Reproduced from Hahne~\cite{hahne2024bvm}, Springer, 2024.}
    \label{fig:overview}
\end{figure*}

\section{Related work}
\label{sec:related}
\myboldcommand{Adaptive and learned beamforming.} Adaptive beamformers compute the channel weights from the data, e.g., by minimizing the output variance~\cite{synnevag2005mv}, by weighting with the coherence of the aperture signals~\cite{hollman1999cf} or by multiplying the delayed signals pairwise~\cite{matrone2015dmas}. Deep learning has been used to replace parts or all of this chain~\cite{vansloun2020deep}, e.g., to compound a single plane wave into a multi-angle image~\cite{gasse2017compounding}, to beamform and despeckle jointly~\cite{hyun2019beamforming}, to learn adaptive and compressive beamforming~\cite{khan2020adaptive}, to estimate coherence~\cite{wiacek2020coherenet} or to segment directly from channel data~\cite{nair2020deep}. Two closely related methods learn apodization. ABLE~\cite{luijten2020able} predicts the apodization of each pixel from its delayed channel samples with a small network, and ApodNet~\cite{chen2021apodnet} learns apodization for synthetic transmit aperture imaging. Both are trained against a beamforming target. In BeamLearner, the aperture can be trained through a downstream objective such as MB localization.

\myboldcommand{Differentiable beamforming.} Expressing DAS with differentiable operations allows image-domain objectives to update acquisition or medium parameters by gradient descent. Simson~\emph{et al.} use this to estimate the speed of sound~\cite{simson2023differentiable}, and vbeam~\cite{kvalevag2023vbeam} offers a fast differentiable beamformer for such optimization tasks. Reference implementations of conventional beamformers are provided by the UltraSound ToolBox~\cite{rodriguez2017ustb} and the PICMUS framework~\cite{liebgott2016picmus}.

\myboldcommand{Aberration correction.} Where the speed of sound varies, fixed delays defocus the image. Isolated MBs can then serve as guide stars to estimate aberration laws, as in transcranial ULM~\cite{demene2021transcranial}. Matrix approaches estimate such corrections from the backscattered data, e.g., by singular value decomposition~\cite{bendjador2020svd} or the distortion matrix~\cite{lambert2020distortion}. These methods correct the delays, whereas BeamLearner keeps the delays fixed and learns the receive amplitudes.

\myboldcommand{Deep learning for ULM.} Deep-ULM~\cite{vansloun2021deepulm} and mSPCN~\cite{liu2020deep} regress super-resolved MB maps from beamformed frames using sub-pixel convolution~\cite{shi2016real}, spatio-temporal networks exploit the bubble motion~\cite{milecki2021spatiotemporal}, and RF-ULM localizes bubbles from the RF wavefronts without beamforming~\cite{rfulm}. The PALA dataset~\cite{heiles2022pala} provides open \emph{in silico} and \emph{in vivo} data together with a common evaluation of seven classical localization algorithms. It is the main benchmark of this study.

\section{Materials and methods}
\label{sec:methods}
BeamLearner trains two networks together (Fig.~\ref{fig:overview}). The first predicts how strongly each receive element contributes to each pixel. The second uses the resulting image to locate bubbles on a finer grid. During training, localization errors propagate back through the weighted sum to the first network. The travel times remain fixed.

\subsection{Differentiable delay-and-sum}
For each pixel indexed by $(t,\theta)$, let $(z,u)$ denote its depth and lateral position. For emission $s$ and receive element $r$, the complex in-phase and quadrature (IQ) signal $x(s,t,r)$ is sampled at time $t-\tau$, where $\tau=\tau(s,t,\theta,r)$. Restoring its phase gives the aligned signal $y$. Coherent DAS sums these signals over $R$ elements and $S$ emissions before taking the magnitude:
\begin{equation}
\begin{aligned}
 y(s,t,\theta,r)&=x(s,t-\tau,r)\exp\bigl[2\pi i f_0(t-\tau+t_0)\bigr],\\
 X_{\mathrm{coh}}(t,\theta)&=\sum_{s=1}^S\sum_{r=1}^R A(s,t,\theta,r)\,y(s,t,\theta,r).
\end{aligned}
\label{eq:das}
\end{equation}
Here $A$ is the receive weight and $f_0$ the demodulation frequency. For steering angle $\alpha_s$ and element position $u_r$, the sampling time is

\begin{equation}
 t-\tau=\frac{z\cos\alpha_s+u\sin\alpha_s+\sqrt{(u-u_r)^2+z^2}}{c}-t_0 ,
 \label{eq:delay}
\end{equation}
with sound speed $c$ and acquisition offset $t_0$. Interpolation uses the sampling time $t-\tau$ relative to the first recorded sample. Phase restoration uses the full travel time $t-\tau+t_0$. The beamformer uses linear interpolation between time samples and fixed delays. The receive \emph{f}-number $F$ is the ratio of depth to aperture width. A smaller value admits more elements until the array limits the width. A binary mask $M(t,\theta,r)$ sets the receive \emph{f}-number to 1.9 for ULM. Rectangular DAS uses $A(s,t,\theta,r)=M(t,\theta,r)$. Supplementary Section~S1 reports the numerical validation of the DAS implementation and its gradients.

\subsection{Learnable apodization}
\label{sec:apod}
The primary ULM models combine emissions differently from coherent DAS. They sum signed contributions across elements first, take the absolute value and then combine emissions. In the primary ULM path, the real and imaginary parts $y_I$ and $y_Q$ pass separately through the same real network $g_\phi$. Each emission and component $q\in\{I,Q\}$ supplies one batch item with $N$ element channels. With logistic sigmoid $\sigma$, the aperture and rectified receive sum are
\begin{equation}
\begin{aligned}
 A_q(s,t,\theta,r)&=M(t,\theta,r)\,
 \sigma\big(g_\phi(y_q(s,\cdot))\big)_{t,\theta,r},\\
 b_q(s,t,\theta)&=\left|\sum_{r=1}^N A_q(s,t,\theta,r)\,y_q(s,t,\theta,r)\right|.
\end{aligned}
\label{eq:apod}
\end{equation}
For rectangular weights, $A_q=M$. For each component, the beamformer either averages $b_q$ over emissions or combines the emissions with a shared fusion U-Net. Independent min--max normalization scales each resulting image $X_q$ to $[0,1]$. The two-component image $X(t,\theta)=(X_I(t,\theta),X_Q(t,\theta))$ supplies the image loss. The localizer receives
\begin{equation}
 X_{\mathrm{SR}}(t,\theta)=
 \frac{X_I(t,\theta)+X_Q(t,\theta)}
 {\max_{t,\theta}\big(X_I(t,\theta)+X_Q(t,\theta)\big)}.
\end{equation}
Taking the absolute value before averaging removes the sign of each component, so compounding across emissions is incoherent.

The two designs for $g_\phi$ differ in their use of spatial context. The first replaces the image-based U-Net of the conference version~\cite{qin2020u2net} with a U-Net with a ResNet-34 encoder~\cite{ronneberger2015unet,he2016resnet,iakubovskii2019smp} (\num{24.8}~M parameters). It sees the delayed signals of all elements in a spatial neighbourhood and can thus adapt the weights to the local echo structure. The second design is a lightweight per-pixel network without spatial context. It consists of three $1\times1$ convolutions ($N\to64\to64\to N$ channels with ReLU activations), applied to the delayed signals of each pixel after normalization to unit root-mean-square across the elements. This network corresponds to a small multilayer perceptron shared over the image, similar to ABLE~\cite{luijten2020able}, and has only \num{21}~k parameters.

The coherent ULM path instead uses the min--max normalized envelope $|X_{\mathrm{coh}}|$ from~\eqref{eq:das} for both $X_I$ and $X_Q$. With rectangular weights (Rect-Coh), $A=M$. The coherent pixel network (Pixel-Coh) concatenates the masked I and Q vectors per emission, normalizes them jointly across $2N$ channels and uses a $2N\to64\to64\to N$ pixel network to predict one sigmoid weight shared by both quadratures of each active element.

\subsection{Super-resolution and training}
The low-resolution image $X_{\mathrm{SR}}(t,\theta)$ is passed to a super-resolution (SR) network that follows the mSPCN design~\cite{liu2020deep}: a $9\times9$ convolution with 64 channels, five residual blocks, a long skip connection and a sub-pixel convolution layer~\cite{shi2016real} that upsamples by the scale factor $R$. Its output $\widehat H(t,\theta)$ provides an MB score on a grid that is $R$ times finer than the beamforming grid.

Does localization require a prescribed intermediate image? Training uses a localization loss with an optional image loss. The target $H_{\mathrm{GT}}\in[0,1]^{RT\times R\Theta}$ places the simulated bubbles on the fine grid and blurs them with a $9\times9$ Gaussian kernel ($\sigma=1$ fine pixel)~\cite{liu2020deep}. The beamforming grid has $T$ rows and $\Theta$ columns. With spatial indices omitted,
\begin{align}
 \mathcal L_T &= \lambda_y\mathcal L_{\mathrm{img}}+\lambda_h\mathcal L_{\mathrm{loc}},\label{eq:loss}\\
 \mathcal L_{\mathrm{img}} &= \lVert X-\mathcal D(H_{\mathrm{GT}},R)\rVert_2^2,\notag\\
 \mathcal L_{\mathrm{loc}} &= \lVert\widehat H-\lambda_g H_{\mathrm{GT}}\rVert_2^2+\lVert\widehat H\rVert_1.\notag
\end{align}
Each term averages over its entries. The operator $\mathcal D$ downsamples the target with anti-aliasing and repeats it for both components. The factor $\lambda_g$ amplifies the sparse target and the $\ell_1$ penalty suppresses spurious responses. Setting $\lambda_y=0$ lets localization alone guide the aperture. A positive $\lambda_y$ also rewards agreement with the downsampled bubble map.

\subsection{Localization}
\label{sec:loc}
MBs are detected as local maxima of $\widehat H(t,\theta)$ by non-maximum suppression in a $3\times3$ neighbourhood~\cite{hahne2023ius}, followed by a threshold. A maximum at the high-resolution index $(k,l)$ is mapped to the position $\mathbf{o}+(k+\delta,\,l)/R$ in wavelengths, where $\mathbf{o}$ is the image origin. The offset $\delta=(1-\rho)/2$ compensates the resampling of the label maps in depth by the factor $\rho$ from the RF sampling grid to the beamforming grid, which uses the pixel-centre convention ($\rho=84/256$ and $\delta=0.34$ for PALA). For each trained model, the selected threshold maximizes the Jaccard index before tracking on clean validation data. It remains fixed for clean, cluttered and rat tests unless explicitly stated (supplementary Section~S5).

\section{Experiments}
\label{sec:setup}
The primary comparison is between \textbf{Rect} and \textbf{Pixel}. Rect gives equal weight to all active elements. Pixel learns a separate weight for each element at each pixel from localization alone. Both use the same localizer architecture and average over emissions. A third model, \textbf{Pixel-Img}, adds supervision of the intermediate image.
\begin{table}[t]
\centering
\caption{\textbf{Datasets and experimental roles.} Acq. denotes acquisitions and PW denotes plane waves per acquisition.}
\label{tab:data}
\setlength{\tabcolsep}{2.5pt}
\footnotesize
\begin{tabular}{llccl}
\toprule
Data & Content & Acq. & PW & Use\\
\midrule
PALA~\cite{heiles2022pala} & \emph{in silico} MB flow & 20 & 3 & ULM, 4/1/15$^\dagger$\\
PALA rat~\cite{chavignon2023ratdata} & \emph{in vivo} brain & 25 & 5 & ULM, test only\\
\midrule
PICMUS~\cite{liebgott2016picmus} & phantoms, \emph{in vivo} carotid & 4 & 75 & B-mode fold\\
 & simulated phantoms & 2 & 75 & training only\\
INS~\cite{bell2019cubdldata} & phantoms & 7 & 75 & B-mode fold\\
MYO~\cite{bell2019cubdldata} & phantoms & 5 & 75 & B-mode fold\\
UFL~\cite{bell2019cubdldata} & phantoms (demodulated) & 4 & 75 & B-mode fold\\
OSL~\cite{bell2019cubdldata} & phantoms & 2 & 75 & B-mode fold\\
TSH~\cite{zhang2018high} & \emph{in vivo} & 1 & 31 & B-mode fold\\
JHU~\cite{li2020beamforming} & \emph{in vivo} breast & 11 & 73--75 & B-mode fold\\
MICCAI~\cite{simson2023differentiable} & k-Wave, sound speed varied & 13 & 75$^\ast$ & B-mode fold\\
\bottomrule
\multicolumn{5}{l}{$^\dagger$sequences for training/validation/test. $^\ast$synthesized, see Section~\ref{sec:data}.}
\end{tabular}
\end{table}

\subsection{Datasets}
\label{sec:data}
All datasets in Table~\ref{tab:data} use 128-element linear arrays. For PALA, one acquisition corresponds to a sequence of \num{1000} simulated frames or a block of 800 rat brain frames.

\myboldcommand{ULM.} The localization experiments use the \emph{in silico} flow data of the PALA dataset~\cite{heiles2022pala}, which simulates MBs flowing through a vascular phantom imaged at \SI{15.625}{MHz} (pitch \SI{0.11}{mm}) with three plane waves at \ang{0} and $\pm$\ang{4.76}. The RF channel data are converted to IQ data and beamformed on the PALA grid of $84\times143$ pixels with a spacing of one wavelength ($\lambda=\SI{98.6}{\micro m}$). Training uses sequences 16 to 19, threshold selection uses sequence 20 and testing uses sequences 1 to 15 (\num{15000} frames). Importantly, the test sequences are used neither for training nor for hyperparameter selection.

The transfer test uses the open rat brain recording of the PALA group~\cite{chavignon2023ratdata}, which was acquired after skull removal with a \SI{15.625}{MHz} linear array (L22-14v, pitch \SI{0.1}{mm}) at 1000 frames per second during the infusion of a contrast agent. Of the five plane waves, the models use the three at \ang{0} and $\pm$\ang{6}. Beamforming uses the RF data on a one-wavelength grid of $90\times128$ pixels. As in PALA, tissue suppression in each emission uses a singular value decomposition filter (four components removed) and a Butterworth band-pass between 50 and \SI{250}{Hz}. The analysis covers the first \num{20000} frames (\SI{20}{s}). The animal experiment was approved by the ethics committee C2EA-59 (APAFIS \#22544) in accordance with Directive 2010/63/EU.

\myboldcommand{B-mode.} To cover a broader range of probes, media and scanners, the B-mode study includes all public plane-wave datasets with 128-element arrays accessible at the time of the study (Table~\ref{tab:data}). These are the PICMUS challenge~\cite{liebgott2016picmus}, the Task~1 data of CUBDL~\cite{bell2020cubdl,hyun2021cubdl} from the sites INS, MYO, UFL, OSL and TSH, the post-challenge \emph{in vivo} breast acquisitions of JHU~\cite{li2020beamforming} and the k-Wave simulations released for the MICCAI 2023 autofocusing study~\cite{simson2023differentiable}. The latter were acquired with synthetic transmit aperture, i.e., one element at a time. The linearity of beamforming allows synthesis of 75 plane waves between \ang{-16} and \ang{16} by delaying the single-element transmissions in the Fourier domain and summing them. Because the beamformer assumes \SI{1540}{m/s}, the uniform media of this set cover a speed-of-sound mismatch from \SI{-120}{} to \SI{+30}{m/s}. The CUBDL acquisitions with 80-element arrays (EUT) are excluded, as the apodization networks expect 128 input channels. Each loader was checked against the reference reconstructions provided with the data (supplementary Section~S4).

\subsection{ULM protocol}
\label{sec:setup-ulm}
\myboldcommand{Tracking and matching.} The evaluation follows the PALA protocol~\cite{heiles2022pala}. Localizations are tracked over consecutive frames by Hungarian linking~\cite{kuhn1955hungarian} with a maximum distance of $2\lambda$ and a minimum track length of 15 frames. In each frame, tracked localizations are then paired one-to-one with the simulated bubbles by the greedy PALA rule, where a pair counts as a true positive if its distance is below $\lambda/4$. Unpaired bubbles count as false negatives and unpaired localizations as false positives. 

\myboldcommand{Detection and position error.} The Jaccard index $\mathrm{TP}/(\mathrm{TP}+\mathrm{FN}+\mathrm{FP})$ penalizes both missed bubbles and false detections. Precision measures the fraction of detections that match a bubble and recall the fraction of bubbles detected. All three metrics use counts pooled over test frames. Root mean square error (RMSE) measures position error among matches, both overall and separately in depth and laterally. A method that misses difficult bubbles may have a low RMSE, so detection scores accompany each comparison of position errors.

\myboldcommand{Classical references.} The Gaussian fit serves as the reference because it has the highest tracked Jaccard index among seven classical methods evaluated on the distributed IQ data. Tests on rectangular DAS images included peak detection without refinement, weighted averaging and radial symmetry. Radial symmetry serves as the baseline for the learned localizer.

\myboldcommand{Vascular maps.} The same rendering procedure converts simulated and estimated bubble positions into density maps. After Gaussian smoothing ($\sigma=\lambda/5$), square-root compression and normalization to each map's maximum, the structural similarity index (SSIM) quantifies agreement between the maps.

\myboldcommand{Rat brain evaluation.} In the absence of ground truth, the evaluation measures track yield, coverage and consistency. The tracking rules and thresholds remain fixed at the settings used in simulation. Coverage (saturation) is the fraction of pixels visited by at least one track over time. Odd- and even-numbered tracks form two separate maps. The measure of consistency is the spatial wavelength at which Fourier ring correlation (FRC) between the maps crosses $1/7$~\cite{hingot2021frc,hingot2019microvascular}. All \emph{in vivo} maps are rendered on the $\lambda/8$ grid of the learned localizations, since a finer grid would leave periodically empty pixels that both FRC halves share. The displayed rat brain maps use one-pixel smoothing and cube-root compression. As classical reference, radial symmetry is applied to the 40 brightest local maxima of each rectangular DAS frame.

\myboldcommand{RF-ULM comparator.} The PALA benchmark in RF-ULM~\cite{rfulm} used the semi-global sub-pixel convolutional network (SG-SPCN) at upsampling factor $R=8$. The archived checkpoint operates on three $256\times128$ IQ arrays per frame. BeamLearner applies its $R=8$ head to a single $84\times143$ beamformed image. Equal scale factors thus imply different output sizes.

RF-ULM and DAS receive the same clean channel data. Tracking, pairing and density rendering follow the same protocol for all methods. The training history of the RF-ULM checkpoint could not be independently verified. Supplementary Section~S5 identifies the archived weights and inference settings.

\myboldcommand{Analytical apertures.} The training-free comparison replaces the rectangular weights of coherent three-wave DAS with Tukey (25\%) or Hann windows over the active aperture, optionally multiplies the envelope by the coherence factor (CF) of the compounded element signals~\cite{hollman1999cf}, and varies the receive \emph{f}-number from 0.5 to 2.5. Radial symmetry then localizes the 40 brightest maxima as above (supplementary Section~S9).

\myboldcommand{Additional variants.} All variants share the delays, $F=1.9$ mask and SR architecture (Table~\ref{tab:variants}). Rect uses rectangular weights, Pixel learns weights per pixel and U-Net uses spatial context. Pixel and U-Net learn from localization alone. The suffix -Img adds image supervision, -Coh denotes coherent compounding and -Fus denotes a fusion U-Net.

\begin{table}[t]
\centering
\caption{\textbf{ULM variants by receive weights and plane-wave compounding.} Pixel-Late averages element maps after SR.}
\label{tab:variants}
\footnotesize
\begin{tabular*}{\linewidth}{@{\extracolsep{\fill}}lccc@{}}
\toprule
Compounding & Rectangular & Per-pixel & Spatial\\
\midrule
Average & Rect & Pixel & U-Net\\
Average, image loss & -- & Pixel-Img & U-Net-Img\\
Coherent & Rect-Coh & Pixel-Coh & --\\
Learned fusion & Rect-Fus & -- & U-Net-Fus\\
Average, late sum & -- & Pixel-Late & --\\
\bottomrule
\end{tabular*}
\end{table}

U-Net-Fus follows the conference design and has three clean runs but only one clutter sweep and one rat evaluation. The single U-Net run appears only in supplementary Sections~S5--S6. Pixel-Late uses the same parameters as Pixel but runs SR separately on each element's apodized I and Q magnitudes, then averages the resulting maps incoherently.

\myboldcommand{Simulated clutter.} A correlated perturbation added to the IQ data before beamforming simulates clutter. The four levels ($-10$, $-6$, $-3$ and $-1$~dB) specify amplitude scaling before smoothing, with $-1$~dB the strongest. Each comparison pairs results by sequence and training seed. The noise draws can differ between architectures in the sweep. The weight analysis uses identical draws (supplementary Sections~S5 and S6).

Additional versions of Rect, Pixel and Pixel-Img underwent training with a fresh clutter level drawn for each frame. Frames remained clean with probability 0.25. Otherwise, $L$ was drawn uniformly from $[-10,-1]$~dB. Each of the three fits per variant underwent the same clean validation and test protocol as its unaugmented counterpart.

\subsection{B-mode protocol}
\label{sec:setup-bmode}
The B-mode study uses Leave-One-Site-Out (LOSO) evaluation. For each of the eight sites in Table~\ref{tab:data}, the networks are trained on all other sites and tested on the held-out site, which gives 47 test acquisitions in total. At test time, each network receives the central plane wave. The training loss is the $\ell_1$ distance between log-compressed images (\SI{60}{dB}).

\myboldcommand{Beamforming and enhancement.} The goal is to reconstruct from one emission the image obtained by coherently combining all emissions (Tukey 25\%, $F=1.75$)~\cite{hyun2021cubdl}. The apodization networks act on the delayed analytic signals, followed by coherent summation and envelope detection. Gain-normalized versions rescale the weights at each pixel such that their sum equals the number of active elements, so that the aperture shape can be learned but not the local gain. As a learned post-processing reference, the super-resolution network of Section~\ref{sec:methods} is trained with $R=1$ on the rectangular DAS image. Non-learned baselines are DAS with rectangular, Tukey (25\%) and Hann windows, coherence factor weighting~\cite{hollman1999cf}, minimum variance beamforming~\cite{synnevag2005mv}, filtered delay-multiply-and-sum (F-DMAS)~\cite{matrone2015dmas} and a Gaussian low-pass of the log-compressed DAS image whose axial and lateral widths are tuned on the training sites of each fold. Supplementary Section~S4 details the adaptive baselines and example selection.

The CUBDL fidelity metric~\cite{hyun2021cubdl} scores pixels where the compound envelope $r$ is at least $-40$~dB relative to its maximum. The estimate $x$ has a floor of 0.01 times its own peak. The dimensionless mean absolute log error is $\langle|\ln r-\ln(gx)|\rangle$, with $g=\mathrm{median}(r/x)$ over the scored pixels of each acquisition. Normalized cross-correlation (NCC) is the normalized inner product of the masked envelopes. Peak signal-to-noise ratio (PSNR) uses a separate least-squares gain $\sum rx/\sum x^2$. Additional metrics include the PICMUS contrast, the generalized contrast-to-noise ratio (gCNR)~\cite{rodriguez2020gcnr} and the \SI{-6}{dB} point widths on the experimental phantoms, the lateral speckle size as the half-maximum width of the envelope autocovariance (median over $64\times64$ tiles), and the spatial gain deviation, i.e., the standard deviation of the smoothed log ratio between a reconstruction and rectangular DAS.

Figure~\ref{fig:crosssite} shows two acquisitions from distinct sites. The maps average errors over scored pixels in $11\times11$ neighborhoods, whereas each reported MAE covers all scored pixels in the image.

\begin{figure*}[!t]
	\centering
    \includegraphics[width=\linewidth]{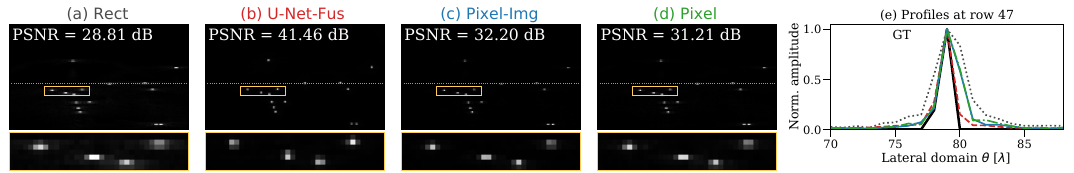}
    \includegraphics[width=\linewidth]{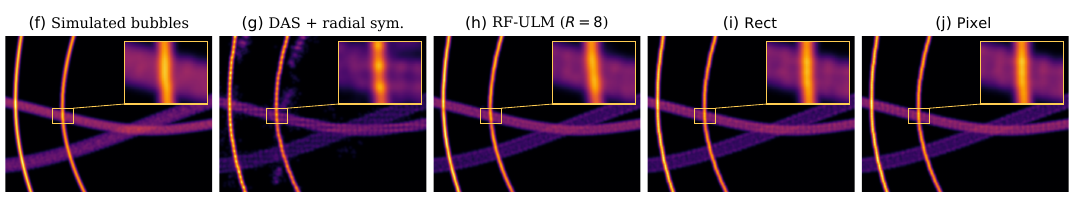}
    \caption{\textbf{PALA simulation.} (a)--(d) Reconstructions of the first test frame. (e) Normalized profiles along the dotted line, with the target in black. (f)--(j) Simulated and tracked bubble densities across all test frames in the central $40\lambda\times30\lambda$ region (seed 1 for Rect and Pixel). The strips below (a)--(d) and the insets in (f)--(j) magnify the boxed regions by $4\times$.}
    \label{fig:bmode-example}
\end{figure*}

\subsection{Implementation}
Differentiable DAS and all networks are implemented in PyTorch~\cite{paszke2019pytorch}. The BeamLearner repository (\beamlearnerrepo) contains the beamformer source code.
Training and timing use a single NVIDIA RTX 2000 Ada laptop GPU (\SI{8}{GB}). Training uses Adam~\cite{kingma2015adam} and a cosine learning rate schedule~\cite{loshchilov2017sgdr}. ULM training runs for 40 epochs starting at a learning rate of $10^{-3}$ with $R=8$, $\lambda_y=100$ (zero for Pixel, U-Net and Pixel-Late), $\lambda_h=10$ and $\lambda_g=50$. Accumulating gradients over four batches of four frames gives an effective batch size of 16 as in the conference version. For B-mode, the networks are trained for 30 epochs at a learning rate of $10^{-4}$ on four randomly drawn plane waves per acquisition and epoch. B-mode latency is the median over 50 synchronized repetitions after warm-up on the $609\times387$ PICMUS grid.

\myboldcommand{PALA timing.} Timing tests covered 60 clean frames, each with three emissions. Wall-clock time starts with normalized IQ data on the GPU and ends with positions in host memory. This includes beamforming where applicable, inference, peak selection and coordinate conversion, including RF-ULM's fusion across emissions or CPU refinement for radial symmetry. It excludes loading, IQ preparation, tracking and scoring. The reported latency is the median over the 60 frame-specific medians of five calls each. Relative latency divides this value by the corresponding $R=8$ RF-ULM median. Supplementary Section~S5 gives the sampling and timing procedure.

\myboldcommand{Paired comparisons.} ULM means and standard deviations summarize results across seeds after pooling frames within each fit. To give each test sequence equal weight, a second analysis computes Pixel minus Rect for each sequence and seed, averages these differences over seeds and reports the median and range across 15 sequences. Counts across 45 sequence--seed pairs describe consistency. Each fit is reused across sequences and each sequence across fits. The simulator records 20\,000 consecutive frames of one flow phantom, with bubble trajectories continuing across file boundaries. The sequences therefore cannot be treated as independent realizations. All comparisons are descriptive and limited to this phantom. The B-mode analysis averages acquisitions within each held-out site and weights the eight paired site differences equally. Training folds overlap. Acquisition-level counts are exploratory.

\section{Results}
\label{sec:results}

\input{generated/table_pala_benchmark.tex}

\subsection{Microbubble localization}
\myboldcommand{Learning the localizer.} On the same rectangular DAS, replacing radial symmetry with the learned localizer (Rect) increases tracked Jaccard from 63.7\% to 87.98\% and lowers RMSE from $0.099\lambda$ to $0.0634\lambda$ (Table~\ref{tab:pala}). The two estimates use different sets of true positives. Scoring uses the original simulator coordinates. Rounding the reference positions to the nearest grid point gives an RMSE of $0.0510\lambda$ (supplementary Section~S5).

\myboldcommand{Learning the aperture.} With the same SR architecture, Pixel learns the receive weights through localization alone. Clean Jaccard rises from 87.98\% for Rect to 88.63\% for Pixel and matched RMSE falls from $0.0634\lambda$ to $0.0624\lambda$. Lateral RMSE falls from $0.0465\lambda$ to $0.0442\lambda$, while axial RMSE rises from $0.0431\lambda$ to $0.0440\lambda$. Both Jaccard and total RMSE favor Pixel in all \nPairs{} sequence--seed pairs. After averaging paired differences over seeds, the median changes across sequences are $+0.68$ percentage points and $-0.00099\lambda$ (supplementary Table~S2). Pixel-Img, which also uses the image loss, exceeds Rect on Jaccard in \winsEAJacc{} pairs.

\begin{table}[!t]
\centering
\caption{\textbf{Effect of learned receive apodization on microbubble localization.} Models were trained on clean data for the clean evaluation and with clutter augmentation for the \SI{-1}{dB} evaluation. RMSE is reported for matched microbubbles in micrometres ($\lambda=\SI{98.6}{\micro m}$).}
\label{tab:summary}
\small
\begin{tabular*}{\linewidth}{@{\extracolsep{\fill}}llrr@{}}
\toprule
Test & Model & Jaccard $\uparrow$ & RMSE ($\si{\micro m}$) $\downarrow$\\
\midrule
Clean & Rect & 87.98\% & 6.25\\
 & Pixel & 88.63\% & 6.15\\
\midrule
$-1$~dB & Rect & \clAaugOne\% & 10.07\\
 & Pixel, fixed gain & 74.7\% & 8.20\\
 & Pixel & \clGaugOne\% & 7.10\\
\bottomrule
\end{tabular*}
\end{table}

\subsection{Robustness to simulated clutter}

\begin{figure}[!tb]
\centering
\includegraphics[width=\linewidth]{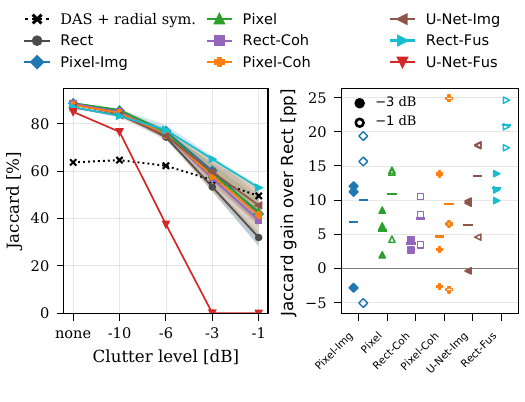}
\caption{\textbf{After clean training, Pixel retains higher Jaccard than Rect at each clutter level.} The left panel shows mean Jaccard and the range across seeds (shading). The right panel shows gains over Rect in percentage points for each matched seed at \SI{-3}{dB} (filled) and \SI{-1}{dB} (open). Bars show means. U-Net-Fus falls outside the plotted range.}
\label{fig:clutter}
\end{figure}

\myboldcommand{Fixed thresholds under clutter.} With clean training (Fig.~\ref{fig:clutter}), Pixel exceeds Rect in pooled Jaccard at each clutter level for all three seeds. At \SI{-1}{dB} the gap reaches \clGainGAOne{} percentage points (\clGOne\% versus \clAOne\%), with \clWinsGAOne{} of \nPairs{} sequence--seed pairs favoring Pixel. Part of this gap reflects the threshold chosen on clean data. Re-optimizing the threshold at each clutter level requires labels for the test condition. With these thresholds, Pixel exceeds Rect for \thWinsBestThree{} of \thSeedsClean{} seeds at \SI{-3}{dB} and \thWinsBestOne{} at \SI{-1}{dB} (mean gain \thGainBestOne{} points at \SI{-1}{dB}). Supplementary Section~S5 compares other variants and peak selection rules.

\begin{figure}[!tb]
\centering
\includegraphics[width=\linewidth]{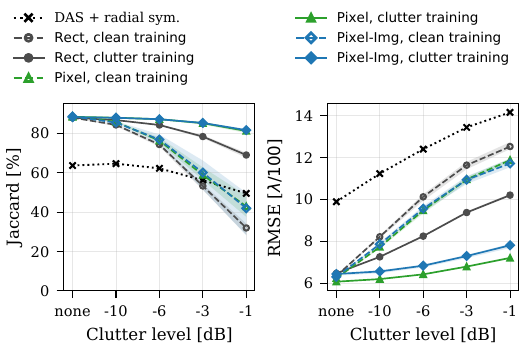}
\caption{\textbf{Training with clutter improves detection for both Rect and Pixel. Pixel retains an advantage at the strongest clutter level.} Dashed lines with open markers show clean training, solid lines show training with clutter, and dotted lines show radial symmetry. Lines and shading indicate the mean and range across three training seeds for each learned model.}
\label{fig:clutter-aug}
\end{figure}

\myboldcommand{Training with clutter.} When both Rect and Pixel train with clutter, Pixel increases Jaccard at \SI{-1}{dB} from \clAaugOne\% to \clGaugOne\% and reduces matched RMSE by \clRmseRedGAaugOne\% (Fig.~\ref{fig:clutter-aug}, Table~\ref{tab:summary}). All \clPairsGAaugOne{} sequence--seed pairs favor Pixel on both endpoints. The median sequence gain is 12.34 percentage points (range 10.04--14.49) and the median RMSE reduction is $0.02974\lambda$ (range $0.02742$--$0.03300\lambda$). 

\myboldcommand{Threshold sensitivity.} The advantage persisted after separate threshold optimization for each model. At \SI{-1}{dB}, the threshold selected on clean data is the best of \thNumTracked{} tested thresholds for both models and all seeds. At no tested threshold does Rect reach the Jaccard index of Pixel (at most \thJAaugBestOneMax\%) or its recall (at most \thRAaugMaxOneMax\% versus \thRGaugSelOneMin--\thRGaugSelOneMax\%). Both models also exceed the $F=1.0$ radial symmetry pipeline (\anFoneThreeJ\% at \SI{-3}{dB} and \anFoneOneJ\% at \SI{-1}{dB}). Pixel-Img also exceeds Rect in \clWinsEAaugOne{} pairs for Jaccard and \clRmseWinsEAaugOne{} for RMSE.

Augmentation barely changes clean Jaccard (Pixel: 88.63 to 88.40\%, Rect: 87.98 to 87.93\%), while RMSE falls to $0.0607\lambda$ for Pixel and rises to $0.0647\lambda$ for Rect. On clean tests, the augmented Pixel has lower RMSE than the augmented Rect in all 15 sequences.

\subsection{Relative weighting and local gain}
A network can redistribute weights among elements or change their sum, adjusting the gain of the entire pixel. The fixed-gain model separates these effects by constraining the sum at each pixel to the number of active elements. At \SI{-1}{dB}, the constrained model lowers matched RMSE from \SI{10.07}{\micro m} to \SI{8.20}{\micro m}. Allowing gain to vary lowers it further to \SI{7.10}{\micro m} (Table~\ref{tab:summary}). Relative weighting at fixed gain preserves \gnShareROne\% of the RMSE reduction and \gnShareJOne\% of the Jaccard gain (supplementary Section~S8).

\myboldcommand{Bubble contrast.} On 16 frames of sequence 1 at \SI{-3}{dB}, rectangular weights give a bubble-to-background ratio (BBR) of \apBbrRectClut~dB. Relative to these weights, Pixel increases BBR by \apBbrGainGClut~dB after clean training and by \apBbrGainGaugClut~dB after augmentation (supplementary Section~S6). Clean-trained Pixel-Img shows similar BBR gains across seeds despite variable detection performance.

\subsection{Sparse receive apertures}
The sparse array experiments retained every second or fourth receive element during training and testing. On clean frames, the relative RMSE reduction from clutter-trained Pixel over clutter-trained Rect grew from \dgRmseRedFullClean\% with 128 elements to \dgRmseRedTwoClean\% with 64 and \dgRmseRedFourClean\% with 32. Pixel had lower RMSE in all \dgPairsFourClean{} sequence--seed pairs at each sparsity (supplementary Section~S7).

\subsection{Alternative beamforming and localization strategies}
\myboldcommand{Analytical apertures.} On clean data, neither tapering nor CF improves on rectangular weights at $F=1.9$ (supplementary Table~S6). Jaccard falls from \anRectCleanJ\% to \anHannCleanJ\% (Hann), \anTukeyCleanJ\% (Tukey) and \anCfCleanJ\% (CF). At $F=1.9$, CF improves Jaccard by \anCfGainOneJ{} points at \SI{-1}{dB}. The receive \emph{f}-number matters more. At $F=1.0$, Jaccard reaches \anFoneCleanJ\% on clean data and rises from \anRectOneJ\% to \anFoneOneJ\% at \SI{-1}{dB}, while RMSE falls to $\anFoneCleanR\lambda$ and $\anFoneOneR\lambda$, respectively. Wider apertures ($F\le0.75$) increase the error again.

\myboldcommand{Direct RF localization.} With three waves and common tracking (Table~\ref{tab:pala}), RF-ULM at $R=8$ achieves \rfPalaJacc\% Jaccard and $\rfPalaRmse\lambda$ matched RMSE. Rect detects a larger fraction of the reference bubbles, while RF-ULM has lower error on its matches, particularly in depth ($\rfPalaAx\lambda$ versus $0.0431\lambda$). The density maps in Fig.~\ref{fig:bmode-example}(f)--(j) integrate detections over time.

\myboldcommand{Summation order.} Summing the receive signals before SR favors clean localization. Applying SR separately to each element and averaging the maps (Pixel-Late) lowers clean Jaccard to \slJacc\%. At \SI{-3}{dB}, Pixel-Late reduces matched error relative to Pixel in \slWinsGRmseThree{} of \slPairs{} pairs, with higher computational cost and seed-dependent detection (supplementary Section~S5).

Among BeamLearner variants, Rect-Coh has the lowest clean RMSE ($0.0609\lambda$). U-Net-Img, Rect-Fus and U-Net-Fus all have lower mean Jaccard than Rect. Fig.~\ref{fig:bmode-example}(a)--(d) shows each model's middle seed ranked by mean PSNR over \psnrFrames{} test frames. U-Net-Fus most closely reproduces the low-resolution target, with a PSNR of \SI{41.46}{dB} on the illustrated frame. Across \psnrFrames{} test frames, the median of the three seed means for U-Net-Fus is \psnrCmed~dB (range \psnrCmin--\psnrCmax~dB), compared with \psnrBvm~dB for the conference checkpoint.

\subsection{Transfer to \emph{in vivo} data}
\label{sec:invivo}
\input{generated/table_invivo.tex}

\begin{figure*}[!t]
\centering
\includegraphics[width=\linewidth]{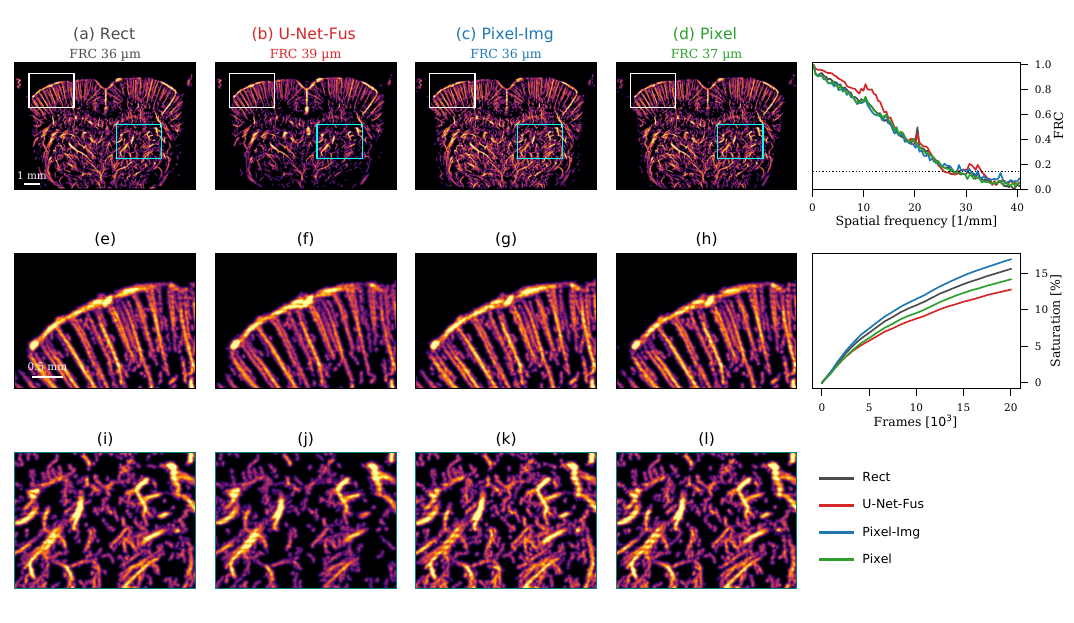}
\caption{\textbf{Rat brain ULM with models trained in simulation (seed 1).} In (a)--(d), white and cyan boxes mark the cortical and deeper regions shown at the same magnification in (e)--(h) and (i)--(l), respectively. Curve colors match the column titles. The dotted line marks the FRC threshold of $1/7$. Saturation measures the fraction of pixels visited by tracks.}
\label{fig:invivo}
\end{figure*}

\myboldcommand{Track yield and coverage.} On the rat recording (Fig.~\ref{fig:invivo}, Table~\ref{tab:invivo}), Pixel-Img forms \ivTracksE{} thousand tracks on average versus \ivTracksA{} thousand for Rect, a gain of \ivTrackGainEAMin--\ivTrackGainEAMax\% across matched seeds. Pixel exceeds Rect in two of three seeds. With coherent compounding, Pixel-Coh yields \ivTracksI{} thousand tracks, \ivTrackGainIHMin--\ivTrackGainIHMax\% more than Rect-Coh. Over \SI{20}{s}, tracks visit \ivOccA\% of map pixels for Rect and \ivOccE\% for Pixel-Img. Fragmentation can increase track counts without adding new vessels.

\myboldcommand{Split-map consistency.} On rectangular DAS the FRC crossing shifts from \ivFrcRS~\si{\micro m} with radial symmetry to \ivFrcA~\si{\micro m} with learned localization (Rect). With the auxiliary image loss and a learned aperture (Pixel-Img) it is \ivFrcE~\si{\micro m}. Thus the comparison with radial symmetry also changes the localizer. The maps differ in track count, and uneven occupancy of the eight subpixel positions can produce periodic patterns along large axial vessels in both halves. The analysis therefore repeated the split \ivMatchedRepeats{} times with random halves of whole tracks at a common count of \ivMatchedTracks{} tracks. Learned localization still lowers the crossing relative to radial symmetry (\ivFrcKRS{} to \ivFrcKA~\si{\micro m}), whereas Rect, Pixel and Pixel-Img agree within \SI{3}{\micro m} (\ivFrcKA, \ivFrcKG{} and \ivFrcKE~\si{\micro m}). A uniform jitter of $\pm\lambda/16$ before rendering raises all crossings by 1--3~\si{\micro m} and preserves this order. These observations do not establish anatomical accuracy or a change in spatial resolution.

\subsection{Single plane-wave B-mode imaging}
\input{generated/table_bmode_benchmark.tex}

\begin{figure*}[!t]
\centering
\begin{minipage}{.84\linewidth}
\includegraphics[width=\linewidth]{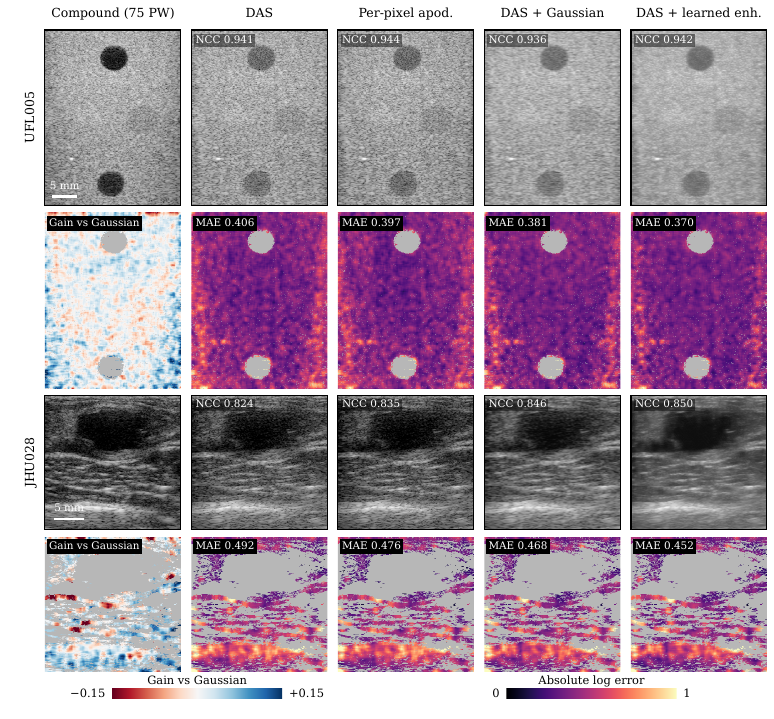}
\caption{\textbf{Single plane-wave B-mode imaging} (\SI{60}{dB}). The first column shows the coherent compound of all 75 plane waves (PW) from each acquisition. The four methods to the right use only the central plane wave from that acquisition. NCC and mean absolute log error (MAE) measure agreement with the compound. Below each compound, blue and red indicate lower and higher error, respectively, for learned enhancement versus Gaussian filtering. Other maps show absolute log error. Gray marks excluded pixels.}
\label{fig:crosssite}
\end{minipage}
\end{figure*}

Table~\ref{tab:bmode} summarizes the LOSO benchmark. Among the fixed windows, rectangular DAS is closest to the compound on average, whereas the Hann window raises the phantom contrast at the cost of a wider lateral point response and a lower fidelity. The adaptive beamformers narrow the lateral point response, most of all minimum variance (0.34 instead of \SI{0.80}{mm}), but deviate further from the compound, with an NCC between 0.745 (coherence factor) and 0.801 (F-DMAS).

\myboldcommand{Learned apodization.} The pixel aperture reduces the mean absolute log error from 0.392 for rectangular DAS to 0.384. Constraining its gain returns the error to 0.392 at the precision shown and reduces spatial gain deviation from 0.52 to \SI{0.08}{dB}. At seven of eight sites the pixel aperture lowers error relative to rectangular DAS. After gain normalization the site means differ from rectangular DAS by at most 0.003 at the precision shown (supplementary Table~S1). This pattern is consistent with local gain adjustment accounting for most of the improvement. Both U-Net apertures have higher mean error than rectangular DAS.

\myboldcommand{Learned enhancement.} With $R=1$, learned enhancement reduces mean error from 0.368 for tuned Gaussian filtering to 0.355. Enhancement has lower error at \siteWins{} of eight sites. Paired differences range from $-0.0302$ at INS to $+0.0105$ at MICCAI. MICCAI and TSH favor Gaussian filtering (supplementary Table~S1). Mean NCC is 0.924 versus 0.922, with no equivalence criterion specified.

In Fig.~\ref{fig:crosssite}, enhancement reduces the mean absolute log error from 0.406 to 0.370 in UFL005 and from 0.492 to 0.452 in JHU028. Gaussian filtering already reduces these errors to 0.381 and 0.468. The difference maps show where the remaining gains occur and where smoothing increases error. The dark interiors of the inclusions in UFL005 contribute little to this comparison because the reference mask excludes most of their pixels. The improvement also varies by acquisition. In TSH002, enhancement increases error from 0.233 to 0.250.

\myboldcommand{Image smoothing.} Across sites the lateral speckle size grows from 0.81 to \SI{1.30}{mm}, compared with \SI{0.80}{mm} for the compound. The PICMUS contrast (\SI{11.9}{dB}) and gCNR (0.948) exceed even those of the compound (\SI{11.6}{dB}, 0.922), whereas the lateral width of the point targets grows from 0.80 to \SI{0.95}{mm}. The lower image error thus accompanies broader point responses and smoother speckle.

\subsection{Runtime}
\label{sec:runtime}
On the same GPU and three-wave inputs, RF-ULM takes \tPalaRF~ms per frame at $R=8$ (Table~\ref{tab:pala}). Rect takes \tPalaA~ms and Pixel takes \tPalaG~ms, or $\relPalaA\times$ and $\relPalaG\times$ the measured $R=8$ RF-ULM latency. Both DAS timings include image formation. The middle 50\% of frame times span \iqrPalaRF~ms for $R=8$ RF-ULM, \iqrPalaA~ms for Rect and \iqrPalaG~ms for Pixel. Pixel is faster than $R=8$ RF-ULM on \fasterPalaG{} of 60 frames (supplementary Section~S5). On the larger single-wave PICMUS grid, rectangular DAS and pixel apodization take \tDas{} and \tPix~ms, respectively.

\section{Discussion}
\label{sec:discussion}
On clean PALA frames, most of the Jaccard increase comes from replacing radial symmetry with a learned localizer on the same rectangular aperture. Learning the aperture through the localization loss alone adds 0.65 percentage points. Coherent rectangular DAS gives a larger reduction in matched error than learning the incoherent aperture. RF-ULM achieves still lower error on its own matches at lower Jaccard. The set of detected bubbles therefore matters when comparing positional accuracy.

After clutter augmentation, Pixel gains \clGainGAaugOne{} Jaccard points over Rect at \SI{-1}{dB}. The additional cost is \tPalaDelta~ms per frame. The difference narrows when thresholds are retuned for clean-trained models. After clutter training, Pixel retains its lead even when Rect uses its best tested threshold.

The association between aperture weights, channel coherence and BBR suggests that the pixel network may emphasize constructive contributions and attenuate background. BBR alone cannot explain detection. Pixel-Img has a stable BBR across seeds at \SI{-3}{dB} but variable Jaccard. Aperture gain, the SR network and the threshold chosen on clean data may all contribute. At fixed gain, relative weighting preserves most of the RMSE reduction. Allowing gain to vary accounts for about half of the Jaccard improvement and nearly all of the BBR increase.

Analytical apertures follow from the array geometry and therefore transfer between datasets without retraining. In the PALA simulation, the receive \emph{f}-number was the most effective analytical adjustment for reducing matched error under clutter, presumably because a wider aperture averages incoherent clutter over more elements. At $F=1.9$, coherence weighting also improves Jaccard at \SI{-1}{dB}, though matched error increases slightly. The learned weights stay within the $F=1.9$ mask and can only narrow it, so their lead over the $F=1.0$ pipeline is obtained with fewer active elements. An analytically optimized mask could bound the learned weights, and the gain-constrained variant retains most of the error reduction at fixed local gain. Whether learned weights remain predictable across probes and media remains to be shown.

BeamLearner further assumes a homogeneous speed of sound. Aberration correction, e.g., with isolated MBs as guide stars~\cite{demene2021transcranial,bendjador2020svd,lambert2020distortion}, acts on the delays and is complementary to learning the amplitudes, since corrected delays can enter the differentiable DAS unchanged. The simulation contains no aberration and the rat data were acquired after skull removal, so this combination remains untested.

Transfer depends on the training objective. Pixel-Img yields more tracks than Rect for all three seeds, whereas Pixel does so for two. Pixel-Coh yields more tracks than Rect-Coh despite higher matched error in simulation. Evaluating these differences requires further recordings with independent anatomical references.

The conference study allowed multiple detections to match a bubble. Reapplying that rule brings the retrained models close to the previously reported scores (supplementary Section~S5).

For single plane-wave B-mode imaging, the training target is the coherent compound. A single emission captures only part of its speckle pattern. The gain-normalized controls show that learned apodization reduces the reconstruction error mainly by adjusting local gain. Learned enhancement reduces it further by smoothing speckle, as does Gaussian filtering. The wider lateral point response in Table~\ref{tab:bmode} shows why a lower error alone cannot establish improved spatial resolution. Conversely, minimum variance beamforming narrows the point response while increasing the error relative to the compound. These findings motivate evaluating the aperture with a measure tied to the intended task, as in the localization study.

\myboldcommand{Limitations.} The ULM models are trained on \emph{in silico} data from a single phantom and probe with four training sequences and the seed-to-seed variation measures training repeatability rather than generalization. The \emph{in vivo} test used a single \SI{20}{s} rat brain recording without ground truth. Tracks may fragment, and FRC between split maps measures consistency rather than resolution. Anatomical interpretation would require independent validation. The B-mode study covers eight sites but each fold was trained once, the TSH site contributes a single acquisition, and the compound target shares the central plane wave with the input.

\section{Conclusion}
\label{sec:conclusion}
The presented framework combines differentiable delay-and-sum beamforming with adaptive receive apodization and a super-resolution network. Compared with rectangular apodization, learned apodization brought single plane-wave B-mode images closer to the compounded reference and improved microbubble detection and localization accuracy in simulated ULM under clutter. Even with conventional rectangular apodization, the super-resolution network substantially improved microbubble detection and localization accuracy over radial symmetry in clean simulations.

Local gain adjustments accounted for most of the reduction in B-mode image error. In ULM, learning the relative weights of receive elements preserved most of the reduction in localization error under clutter even at fixed gain. The advantage of learned apodization also grew as fewer receive elements were used, even without added clutter.

Future work could extend this to transcranial ULM by jointly learning receive weights and delay corrections for skull-induced aberrations.

\section*{Data availability}
All datasets are publicly available from their original sources~\cite{heiles2022pala,chavignon2023ratdata,liebgott2016picmus,bell2019cubdldata,li2020beamforming,simson2023differentiable}.

\section*{Acknowledgment}
The BeamLearner source code is available at \beamlearnerrepo.

The author is sincerely grateful to the Hasler Foundation for supporting this work under project number 22027 and thanks the authors of PALA, PICMUS, CUBDL and the MICCAI autofocusing study for making their data and evaluation code openly available. The author also thanks Olivier Couture for fruitful discussions and advice.

The author used generative AI tools to assist with evaluation code and manuscript preparation, including OpenAI Codex for the writing and \LaTeX{} layout of this revision and the graphical abstract layout.

\bibliographystyle{IEEEtran}
\bibliography{manuscript}

\end{document}


\begin{center}
{\Large Supplementary Material}\\[4pt]
{\large BeamLearner: Learnable apodization and super-resolution for delay-and-sum beamforming}\\[4pt]
Christopher Hahne
\end{center}

Sections S1--S4 cover numerical validation and B-mode imaging. Section S5 details ultrasound localization microscopy (ULM) evaluation and timing. Sections S6--S9 examine bubble contrast, channel count, receive gain and aperture width. In the main comparison, Rect assigns equal weights to active receive elements and Pixel learns their weights from microbubble positions.

\section{Numerical validation of differentiable DAS}
The validation tests assessed whether the differentiable delay-and-sum (DAS) implementation reproduces conventional images and whether its derivatives are reliable for training. Validation compared the PICMUS~\cite{liebgott2016picmus} reconstructions with independent NumPy implementations of both interpolation schemes. The tests used one or 75 plane waves (PW), a 25\% Tukey window and $F=1.75$. In a separate synthetic test, the interpolation and phase restoration routine passed finite-difference gradient checks for both channel signals and delays expressed in samples. In-range test positions lay between sample boundaries, where linear interpolation is differentiable.

Across simulated and experimental contrast and resolution phantoms, the maximum relative $\ell_2$ envelope error was $2.10\times10^{-5}$\% for BeamLearner versus NumPy with linear interpolation and 0.00225\% for NumPy versus PICMUS with splines. Comparing BeamLearner with linear interpolation against PICMUS with spline interpolation gave \dasLinErrMin--\dasLinErrMax\% error (normalized cross-correlation, NCC, 0.9978--0.9994). Contrast differed by at most \SI{0.15}{dB} and axial and lateral point widths by at most \SI{0.02}{mm}.
\begin{figure}[!htbp]
\centering
\includegraphics[width=.72\linewidth]{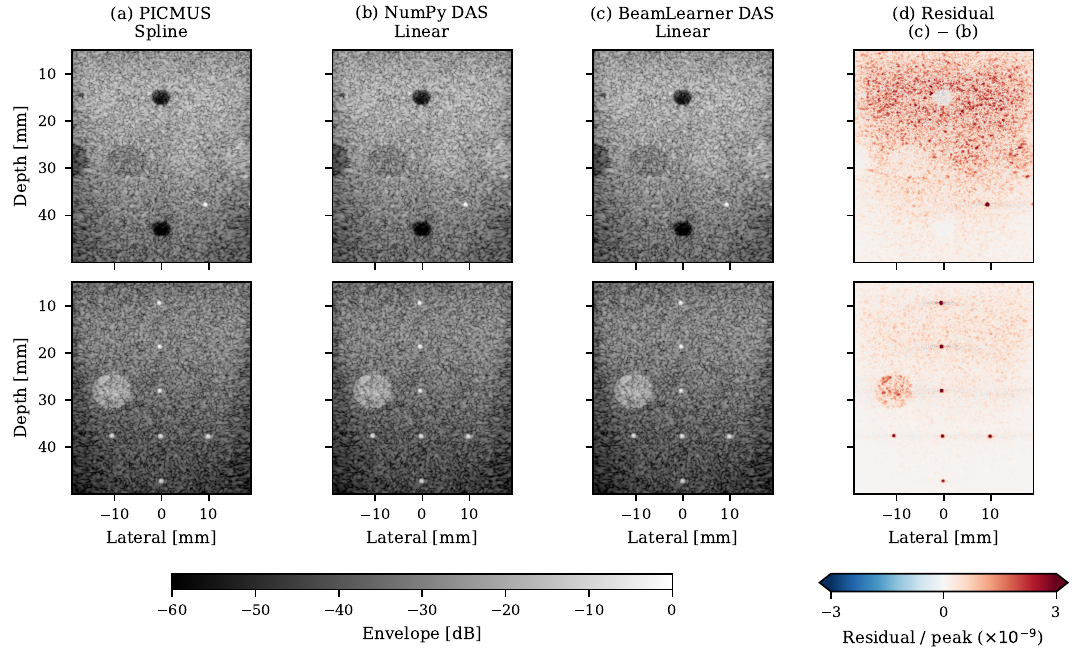}
\caption{PICMUS contrast (top) and resolution (bottom) phantoms reconstructed from 75 plane waves. Columns (a)--(c) show the official spline DAS reference, independent NumPy DAS and BeamLearner DAS, each displayed over \SI{60}{dB} relative to its own peak. Both (b) and (c) use linear interpolation and fixed Tukey weights. Column (d) shows the signed difference (c) minus (b) before log compression, divided by the peak envelope in (b). The colour scale saturates at $\pm3\times10^{-9}$.}
\label{fig:das}
\end{figure}

\clearpage
\section{Learned B-mode apodization}
\begin{figure}[!htbp]
\centering
\includegraphics[width=.94\linewidth]{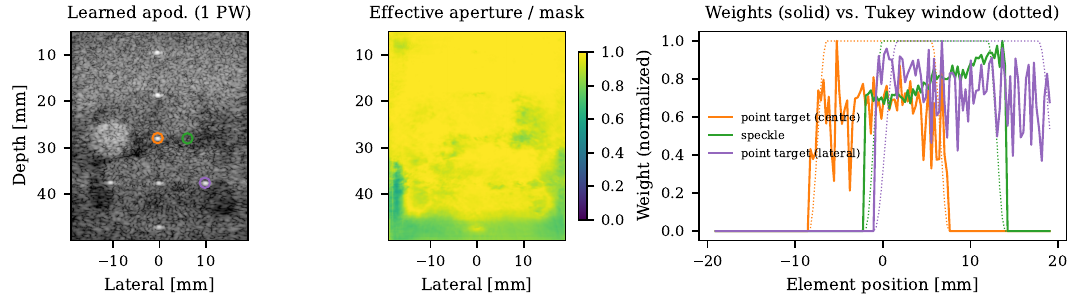}
\caption{\textbf{Example U-Net weights} for the central plane wave of the experimental PICMUS resolution phantom. This exploratory model was trained on INS, MYO and the two PICMUS simulations. The left panel marks the pixels whose normalized weights (solid) and Tukey windows (dotted) appear on the right. The middle panel shows the effective aperture fraction $(\sum_r A_r)^2/(N\sum_r A_r^2)$ for in-phase weights $A_r$ and $N$ active elements. The weights fluctuate more at the point target than in speckle.}
\label{fig:apod}
\end{figure}

How evenly does the network use the available elements? The effective aperture fraction equals one when all active elements have the same nonzero weight. Smaller values indicate that fewer elements dominate the sum. Figure~\ref{fig:apod} illustrates this measure for an exploratory model outside the eight-site comparison.

\section{B-mode results by held-out site}
Per-pixel apodization reduced absolute log error relative to rectangular DAS at seven sites. NCC increased at three sites, decreased at four and was unchanged at the displayed precision at UFL. After gain normalization, the absolute difference between the mean errors of per-pixel and rectangular DAS was at most 0.003 at every site at the precision shown.

Compared with Gaussian filtering, learned enhancement reduced absolute log error in \bmEnhgaussLoneWins{} of \nAcq{} acquisitions and increased normalized cross-correlation (NCC) in \bmEnhgaussNccWins{} of \nAcq{}. Both metrics favored enhancement at the same six of eight sites (Table~\ref{tab:bmode_loso_sites}). MICCAI and TSH favored Gaussian filtering on both metrics, but TSH contributed only one acquisition.

\noindent\textbf{Example selection.} The selection criterion for the two examples was based on the reductions in log error from learned enhancement relative to rectangular DAS and Gaussian filtering. The selected examples lie closest in Euclidean distance to the two site-averaged reductions.
\input{generated/table_journal_sites.tex}

\section{B-mode baselines and acquisition timing checks}
\noindent\textbf{Adaptive baselines.} Minimum variance and filtered delay-multiply-and-sum (F-DMAS) used the same aperture as DAS. The minimum variance beamformer estimates the covariance over subarrays of half the active aperture and over three neighboring pixels in depth, with a diagonal loading of 1\% of its mean eigenvalue. F-DMAS is computed from the delayed analytic signals, whose pairwise products of signed square roots directly yield the component at twice the center frequency that the band-pass filter of F-DMAS selects.

Timing and phase conventions determine whether echoes from different elements align before summation. Deliberate changes to these conventions tested their effect on agreement with the reference images.

\noindent\textbf{B-mode.} Envelope NCC with each reference fell with changes to the timing or phase convention.
\begin{center}
\small
\begin{tabular}{llll}
\toprule
Data & Reference & NCC & NCC with altered convention\\
\midrule
UFL & CUBDL DAS on the same grid & 0.89 & 0.22 without phase restoration\\
JHU024, JHU028 & Supplied DAS & 0.89, 0.97 & 0.29, 0.42 with reversed time offset\\
MICCAI$^\ast$ & Synthetic-aperture DAS & 0.80, 0.81 & 0.14--0.36 with reversed offset or phase\\
\bottomrule
\end{tabular}\\
\footnotesize $^\ast$The \SI{1540}{m/s} and inclusion media, respectively. Transmit focusing differs between reconstructions.
\end{center}
\noindent\textbf{Rat recording.} The time origin equals the sum of the round-trip times to the start depth and through the lens minus the transmit pulse peak time. The coherence factor of singular value decomposition (SVD) filtered echoes peaked at this Verasonics time origin and stayed within 0.3\% of its maximum for offsets of $\pm1.5$ in-phase and quadrature (IQ) samples. It fell by 4.5\% at $+6.6$ samples and 12\% at $-15$ samples. Shifting the supplied IQ images by $7.5\lambda$ in depth gave an envelope NCC of 0.94 with the nominal radio-frequency (RF) reconstruction.

\smallskip
\noindent{\footnotesize Validation scripts in \texttt{scripts/} are \texttt{validate\_bmode\_loaders.py}, \texttt{validate\_dbua\_synthesis.py} and \texttt{validate\_invivo\_loader.py}. The rat loader is \texttt{utils/pala\_invivo\_data.py}.}

\section{ULM evaluation and paired comparisons}
\subsection{Models and detection thresholds}
\noindent\textbf{Variant names.} Rect, Pixel and U-Net denote rectangular, per-pixel and spatially learned receive weights, respectively. Pixel and U-Net learn from localization alone. The suffix -Img adds image supervision, -Coh denotes coherent compounding and -Fus denotes a fusion U-Net. Pixel-Late averages the per-element maps after super-resolution.

\noindent\textbf{Threshold selection.} For each fit, threshold selection pools the scores of up to 200 positive peaks per frame on clean validation sequence 20. Collection stops at the end of the first batch reaching 250 frames (63 batches of four, 252 frames). The 60 candidate thresholds are empirical quantiles at equally spaced probabilities from 0 to 0.999. The threshold that maximizes pooled Jaccard before tracking remains fixed for the clean, cluttered and rat tests.

\noindent\textbf{Grid accuracy.} The discrete maps supervise training only. Scoring uses the original simulator coordinates before rasterization. As a check, snapping all \num{344570} in-field references to their nearest point on the corrected $\lambda/8$ grid gives an RMSE of $0.0510\lambda$. A grid maximum can therefore improve on radial symmetry without any within-pixel refinement.

\smallskip
\noindent\textbf{RF-ULM.} For the checkpoint listed in \texttt{array\_pala\_params\_8x.txt} at commit \texttt{0301025}~\cite{rfulm}, affine maps were fitted to 1000 synthetic points (seed 3008). Evaluation used batches of four frames without display dithering. The archived $R=8$ PALA checkpoint (\texttt{twilight-jazz-476}, epoch 40, \num{658496} parameters) serves as the comparator and timing reference. For each RF-ULM emission, postprocessing extracts peaks in an $11\times11$ window with the repository threshold of 25.112, transforms the coordinates using the emission-specific affine map and averages detections within DBSCAN clusters (radius $0.5\lambda$, minimum one point).

\subsection{Clutter generation and model coverage}
Simulated clutter perturbs the RF-derived IQ data before beamforming. For each frame, let $m$ be the maximum signed sample across emissions, quadratures, elements and time samples. For level $L\in\{-10,-6,-3,-1\}$~dB, the entries of $w$ are independent Gaussian draws with mean zero and variance $0.2\,10^{-2/10}$. The additive perturbation is
\begin{equation}
 m\,10^{L/20}\,\mathcal G_{1.5}\big(10^{10/20}w+\mathrm{sgn}(w)\big).
\end{equation}
The Gaussian filter $\mathcal G_{1.5}$ has standard deviation 1.5 indices along all four axes, correlating the perturbations across emissions and quadratures. The level specifies amplitude scaling before smoothing. Each learned-model sweep resets the test seed to 3008. Noise is generated by data-loader workers after model initialization, so identical draws across architectures are not guaranteed. Comparisons pair results by sequence and training seed. The separate weight analysis in Section~S6 reuses the same noise draws across models.

\noindent\textbf{Clutter tests.} The full sweep used three clean-trained fits each for Rect, Pixel, Pixel-Img, U-Net-Img, Rect-Coh, Pixel-Coh and Rect-Fus, one for U-Net-Fus, and three clutter-trained fits each for Rect, Pixel and Pixel-Img. Pixel-Late (\slSeeds{} fits) was tested only on clean data and at \SI{-3}{dB}.

\subsection{Framewise scores and conference comparison}
The Jaccard index counts correct detections relative to the union of detections and reference bubbles. Root mean square error (RMSE) measures distances for matched pairs only. Distances use the wavelength $\lambda=\SI{98.6}{\micro m}$.

\noindent\textbf{Framewise localization.} Before tracking, one-to-one PALA pairing gave mean Jaccard scores of 95.6\% for Rect and 96.2\% for both Pixel and Pixel-Img on clean data. Their RMSEs were $0.065\lambda$, $0.063\lambda$ and $0.064\lambda$, respectively. U-Net scored 95.2\% and $0.074\lambda$ in its single run.

The conference evaluation allowed repeated matches to the same bubble and reported mean distance. The original paper reported 93.9\% Jaccard and $0.0687\lambda$ mean distance~\cite{hahne2024bvm}. With the conference matching code~\cite{hahne2024bvm}, Rect scored 92.6\% Jaccard with a mean distance of $0.067\lambda$. Pixel and Pixel-Img each scored 93.2\% with $0.066\lambda$. The released conference model, evaluated with a validation-selected threshold, scored 68.5\% with $0.123\lambda$ under that rule and 70.6\% with an RMSE of $0.123\lambda$ under PALA pairing. The depth offset correction in the journal protocol removes an axial bias of $0.042\lambda$.

\subsection{Paired results after tracking}
Each of 15 sequences was evaluated with three training seeds. Each sequence contributed the mean paired difference across seeds. These sequences come from one continuous simulation, so counts describe consistency within this phantom.
With clutter training, Pixel had higher mean Jaccard than Rect on 11 of 15 clean sequences. Rect scored higher on sequences 1, 7, 11 and 15 (Table~\ref{tab:effects}).

\noindent\textbf{Clean training under clutter.} Rect-Coh also improves Jaccard over Rect for each seed. The gains for Pixel-Img over Rect and Pixel-Coh over

U-Net-Fus fails before tracking. At \SI{-3}{dB}, its framewise recall for seed 1 falls from 94.5\% to 14.0\% (U-Net-Img: 84.1\%, Rect-Fus: 82.6\%), and the 15-frame track requirement leaves 153 true positives. The single run cannot separate an interaction between learned aperture and fusion from sensitivity to the seed or the fixed threshold.

\textbf{Summation order.} With Pixel-Late, clean Jaccard falls to \slJacc\% and RMSE rises to $\slRmse\lambda$. Of \slPairs{} sequence--seed pairs, Pixel outperforms Pixel-Late on Jaccard in \slLossesGJacc{} and on RMSE in \slLossesGRmse{}. The corresponding counts for Rect are \slLossesAJacc{} and \slLossesARmse{}. At \SI{-3}{dB}, Pixel-Late reaches \slJaccThree\% Jaccard (\slJaccThreeMin--\slJaccThreeMax\% over seeds), against \clGThree\% for Pixel and \clAThree\% for Rect, and its RMSE is lower than that of Pixel in \slWinsGRmseThree{} of \slPairs{} pairs. The training loss of Pixel-Late remained near that of an empty map for the first \slStall{} epochs, each epoch took about \slEpochRatio{} times as long as for Pixel, and inference takes \tPalaK~ms per frame.
\input{generated/table_effects.tex}

\clearpage
\subsection{Latency relative to RF-ULM}
Timing tests used the same 60 clean test frames (frames 1, 251, 501 and 751 of each sequence), with one frame of three emissions per call. The tests used the first training seed for each BeamLearner variant and the $R=8$ RF-ULM checkpoint. Five warm-up calls per method preceded five passes over the frames. Method order was randomized for each frame on each pass. The GPU was synchronized before and after each call.

\noindent\textbf{Paired latency.} Paired latency is the median of the per-frame differences between each method's runtime and the RF-ULM runtime. Negative differences favor the listed method.
\input{generated/pala_latency.tex}

\section{Receive weights and bubble contrast}
A brighter bubble relative to its background may be easier to detect, but the localizer and detection threshold also affect which peaks survive. The analysis covered 16 frames of sequence 1. To isolate the effect of receive weights from transmit fusion, the analysis summed the magnitudes of the complex receive sums across emissions. Each frame yielded a ratio of the mean squared amplitude at pixels nearest the reference bubbles to that at pixels more than $2\lambda$ from every bubble. The bubble-to-background ratio (BBR) is $10\log_{10}$ of the mean of these ratios across frames. All apertures in Table~\ref{tab:apod} received identical inputs.

At \SI{-3}{dB}, clutter training changed Pixel's effective aperture fraction from \apNeffGClut{} to \apNeffGaugClut{}. Its BBR gain after clutter training ranged from \apBbrGainMinGaugClut{} to \apBbrGainMaxGaugClut~dB across seeds. Pixel-Img illustrates the limits of this measure. Its contrast gains were similar across training seeds even when detection scores varied.
\input{generated/table_apod.tex}

\section{Sparse receive apertures}
Retaining every second or fourth channel of the 128-element recording emulated 64- and 32-element receive arrays, respectively. Training and testing used the same subset of elements (Table~\ref{tab:degraded}). For both sparse arrays, Pixel improved Jaccard and RMSE over Rect in all \dgPairsFourClut{} sequence--seed pairs at \SI{-3}{dB}. On clean data, clutter-trained Pixel reduced matched RMSE relative to Rect by \dgRmseRedFullClean\%, \dgRmseRedTwoClean\% and \dgRmseRedFourClean\% for 128, 64 and 32 channels, respectively. Removing receive channels does not model changes in transmit geometry, element directivity or cross-talk in a physical sparse array.
\input{generated/table_degraded.tex}

\section{Gain-constrained receive aperture}
Can a network improve localization by changing which elements contribute most while keeping the total receive weight fixed? The gain constraint rescales the weights at each pixel so that they sum to the number of active elements. The analysis compares each clutter-trained Pixel model with Rect, with and without the constraint on Pixel.

At \SI{-1}{dB}, gain-constrained Pixel improved Jaccard and RMSE over Rect in all \gnPairsOne{} sequence--seed pairs (Table~\ref{tab:gainnorm}). On clean data the corresponding counts were \gnWinsJClean{} and \gnWinsRClean{} of \gnPairsClean{}. At \SI{-3}{dB}, the constraint reduced the BBR gain of clutter-trained Pixel to \gnBbrNThree~dB. At \SI{-1}{dB}, fixed gain preserved \gnShareROne\% of the RMSE reduction and \gnShareJOne\% of the Jaccard increase. Each percentage compares the constrained improvement over Rect with the corresponding unconstrained improvement.
\input{generated/table_gainnorm.tex}

\clearpage
\section{Receive aperture and \emph{f}-number}
A smaller receive \emph{f}-number $F$ selects a wider aperture at a given depth. With radial symmetry localization at \SI{-1}{dB}, decreasing $F$ from 1.9 to 1.0 improved both detection and position error. Widening the aperture further to $F=0.75$ increased Jaccard slightly while increasing RMSE. The best setting therefore depends on the metric.

For the rows marked CF (coherence factor) in Table~\ref{tab:analytic}, the envelope is multiplied by $\mathrm{CF}=|\sum_e s_e|^2/(N\sum_e|s_e|^2)$~\cite{hollman1999cf}, where $s_e$ is the angle-compounded signal at active element $e$ and $N$ is the number of active elements.

\begingroup
\let\originalcaption\caption
\let\originaltable\table
\renewcommand{\table}[1][]{\originaltable[!htbp]}
\renewcommand{\arraystretch}{0.92}
\renewcommand{\caption}[1]{\originalcaption{\textbf{Tracked Jaccard (\%) and RMSE ($\lambda/100$) by receive aperture and clutter level.} All rows use radial symmetry. Rectangular DAS at $F=1.9$ is the baseline in the article.}}
\input{generated/table_analytic.tex}
\endgroup

\footnotesize
\bibliographystyle{IEEEtran}
\bibliography{manuscript}

%% file: orcid_link.tex
\usepackage{scalerel}
\usepackage{tikz}
\usetikzlibrary{svg.path}

\definecolor{orcidlogocol}{HTML}{A6CE39}
\tikzset{
	orcidlogo/.pic={
		\fill[orcidlogocol] svg{M256,128c0,70.7-57.3,128-128,128C57.3,256,0,198.7,0,128C0,57.3,57.3,0,128,0C198.7,0,256,57.3,256,128z};
		\fill[white] svg{M86.3,186.2H70.9V79.1h15.4v48.4V186.2z}
		svg{M108.9,79.1h41.6c39.6,0,57,28.3,57,53.6c0,27.5-21.5,53.6-56.8,53.6h-41.8V79.1z M124.3,172.4h24.5c34.9,0,42.9-26.5,42.9-39.7c0-21.5-13.7-39.7-43.7-39.7h-23.7V172.4z}
		svg{M88.7,56.8c0,5.5-4.5,10.1-10.1,10.1c-5.6,0-10.1-4.6-10.1-10.1c0-5.6,4.5-10.1,10.1-10.1C84.2,46.7,88.7,51.3,88.7,56.8z};
	}
}

\newcommand\orcidicon[1]{\href{https://orcid.org/#1}{\mbox{\scalerel*{
				\begin{tikzpicture}[yscale=-1,transform shape]
				\pic{orcidlogo};
				\end{tikzpicture}
			}{|}}}}

%% file: generated/macros.tex
\newcommand{\dasRadialJacc}{63.7}

%% file: generated/journal_macros.tex
\newcommand{\anCfCleanJ}{56.8}

\newcommand{\anCfGainOneJ}{2.8}

\newcommand{\anFoneCleanJ}{64.6}
\newcommand{\anFoneCleanR}{0.0899}
\newcommand{\anFoneOneJ}{60.2}
\newcommand{\anFoneOneR}{0.1264}
\newcommand{\anFoneThreeJ}{63.6}

\newcommand{\anHannCleanJ}{54.5}

\newcommand{\anRectCleanJ}{63.7}

\newcommand{\anRectOneJ}{49.5}

\newcommand{\anTukeyCleanJ}{63.0}

\newcommand{\apBbrGainGClut}{5.6}

\newcommand{\apBbrGainGaugClut}{12.6}

\newcommand{\apBbrRectClut}{21.3}

\newcommand{\clAOne}{32.0}

\newcommand{\clAaugOne}{69.0}

\newcommand{\clGOne}{42.9}

\newcommand{\clGainGAOne}{10.9}

\newcommand{\clGainGAaugOne}{12.2}

\newcommand{\clGaugOne}{81.2}

\newcommand{\clPairsGAaugOne}{45}

\newcommand{\clRmseRedGAaugOne}{29}

\newcommand{\clRmseWinsEAaugOne}{45}

\newcommand{\clWinsEAaugOne}{45}

\newcommand{\clWinsGAOne}{45}

\newcommand{\dgPairsFourClean}{45}

\newcommand{\dgRmseRedFourClean}{20}

\newcommand{\dgRmseRedFullClean}{6}

\newcommand{\dgRmseRedTwoClean}{18}

\newcommand{\fasterPalaG}{31}

\newcommand{\gnShareJOne}{47}

\newcommand{\gnShareROne}{63}

\newcommand{\iqrPalaA}{23.1--23.6}
\newcommand{\iqrPalaG}{25.4--26.1}
\newcommand{\iqrPalaRF}{22.7--45.2}

\newcommand{\ivFrcA}{38.4}

\newcommand{\ivFrcE}{36.4}

\newcommand{\ivFrcKA}{43.3}

\newcommand{\ivFrcKE}{45.6}
\newcommand{\ivFrcKG}{44.6}

\newcommand{\ivFrcKRS}{52.7}

\newcommand{\ivFrcRS}{42.4}

\newcommand{\ivMatchedRepeats}{20}
\newcommand{\ivMatchedTracks}{7\,714}
\newcommand{\ivOccA}{14.0}

\newcommand{\ivOccE}{15.7}

\newcommand{\ivTrackGainEAMax}{29}
\newcommand{\ivTrackGainEAMin}{16}

\newcommand{\ivTrackGainIHMax}{65}
\newcommand{\ivTrackGainIHMin}{28}

\newcommand{\ivTracksA}{14.5}

\newcommand{\ivTracksE}{17.7}

\newcommand{\ivTracksI}{18.6}

\newcommand{\nPairs}{45}

\newcommand{\psnrBvm}{37.8}

\newcommand{\psnrCmax}{38.5}
\newcommand{\psnrCmed}{38.3}
\newcommand{\psnrCmin}{32.4}

\newcommand{\psnrFrames}{150}

\newcommand{\relPalaA}{0.89}
\newcommand{\relPalaG}{0.98}

\newcommand{\rfPalaAx}{0.0135}
\newcommand{\rfPalaJacc}{81.72}
\newcommand{\rfPalaRmse}{0.0493}
\newcommand{\siteWins}{6}

\newcommand{\slJacc}{84.7}

\newcommand{\slPairs}{45}

\newcommand{\slWinsGRmseThree}{43}
\newcommand{\tDas}{117}
\newcommand{\tPalaA}{23.2}
\newcommand{\tPalaDelta}{2.3}
\newcommand{\tPalaG}{25.5}

\newcommand{\tPalaRF}{26.0}
\newcommand{\tPix}{177}

\newcommand{\thGainBestOne}{5.1}

\newcommand{\thJAaugBestOneMax}{70.1}

\newcommand{\thNumTracked}{12}

\newcommand{\thRAaugMaxOneMax}{72.9}

\newcommand{\thRGaugSelOneMax}{82.4}
\newcommand{\thRGaugSelOneMin}{80.6}

\newcommand{\thSeedsClean}{3}

\newcommand{\thWinsBestOne}{2}
\newcommand{\thWinsBestThree}{2}

\newcommand{\winsEAJacc}{42}

%% file: generated/table_pala_benchmark.tex
\begin{table*}[t]
\centering
\caption{\textbf{Tracked localization in the PALA simulation.} Detection scores are percentages, RMSE is in $\lambda/100$ and parameter counts are in millions. Bold marks the best BeamLearner scores and the lowest overall RMSE. BeamLearner uses three seeds except for one U-Net-Fus clutter run. RF-ULM uses one seed. RS denotes radial symmetry. DAS uses $F=1.9$ unless indicated. SSIM is reported as the mean across seeds for BeamLearner variants.}
\label{tab:pala}
\setlength{\tabcolsep}{2.2pt}
\resizebox{\linewidth}{!}{%
\begin{tabular}{lcccccccccc}
\toprule
Method & Params & Jaccard\,$\uparrow$ & Precision\,$\uparrow$ & Recall\,$\uparrow$ & RMSE\,$\downarrow$ & RMSE$_\text{ax}$\,$\downarrow$ & RMSE$_\text{lat}$\,$\downarrow$ & SSIM\,$\uparrow$ & Jaccard$_{-3\,\text{dB}}$\,$\uparrow$ & Time [ms] \\
\midrule
\multicolumn{11}{l}{\emph{PALA localization algorithms on the distributed IQ data (\SI{60}{dB})~\cite{heiles2022pala}}}\\
Gaussian fit & -- & 68.1 & 88.4 & 74.7 & 14.1 & 13.8 & 2.8 & 0.904 & -- & -- \\
\midrule\multicolumn{11}{l}{\emph{Differentiable DAS on the RF channel data, PALA localization}}\\
DAS + RS & -- & 63.7 & 85.4 & 71.4 & 9.9 & 8.5 & 5.0 & 0.923 & 56.2 & 24.7 \\
DAS ($F=1.0$) + RS & -- & 64.6 & 85.8 & 72.4 & 9.0 & 8.2 & 3.6 & 0.887 & 63.6 & 24.7 \\
\midrule\multicolumn{11}{l}{\emph{Direct localization from RF-derived IQ, reevaluated with the same tracking and pairing as DAS}}\\
RF-ULM~\cite{rfulm} ($R=8$) & 0.658 & 81.72 & 98.19 & 82.96 & \textbf{4.93} & \textbf{1.35} & 4.74 & 0.981 & -- & 26.0 \\
\midrule\multicolumn{11}{l}{\emph{BeamLearner variants, learned from the RF channel data (mean\,$\pm$\,s.d. over seeds)}}\\
Rect & 0.45 & 87.98\,$\pm$\,0.20 & 99.66\,$\pm$\,0.03 & 88.25\,$\pm$\,0.22 & 6.34\,$\pm$\,0.01 & 4.31\,$\pm$\,0.00 & 4.65\,$\pm$\,0.02 & 0.984 & 53.3\,$\pm$\,1.7 & 23.2 \\
Pixel & 0.47 & \textbf{88.63\,$\pm$\,0.12} & 99.78\,$\pm$\,0.02 & \textbf{88.80\,$\pm$\,0.14} & 6.24\,$\pm$\,0.02 & 4.40\,$\pm$\,0.02 & 4.42\,$\pm$\,0.01 & 0.985 & 58.9\,$\pm$\,3.4 & 25.5 \\
Pixel-Img & 0.47 & 88.58\,$\pm$\,0.12 & \textbf{99.79\,$\pm$\,0.01} & 88.74\,$\pm$\,0.13 & 6.30\,$\pm$\,0.00 & 4.52\,$\pm$\,0.01 & 4.38\,$\pm$\,0.01 & 0.985 & 60.1\,$\pm$\,7.7 & 25.6 \\
U-Net-Img & 25.30 & 86.77\,$\pm$\,0.35 & 99.40\,$\pm$\,0.15 & 87.23\,$\pm$\,0.25 & 7.55\,$\pm$\,0.18 & 4.59\,$\pm$\,0.09 & 5.99\,$\pm$\,0.16 & 0.983 & 59.6\,$\pm$\,5.1 & 33.9 \\
Rect-Coh & 0.45 & 88.43\,$\pm$\,0.13 & 99.73\,$\pm$\,0.02 & 88.64\,$\pm$\,0.15 & 6.09\,$\pm$\,0.02 & 4.26\,$\pm$\,0.01 & \textbf{4.36\,$\pm$\,0.02} & 0.984 & 56.9\,$\pm$\,1.4 & 23.2 \\
Pixel-Coh & 0.48 & 87.94\,$\pm$\,0.09 & 99.60\,$\pm$\,0.01 & 88.25\,$\pm$\,0.08 & 6.29\,$\pm$\,0.03 & 4.37\,$\pm$\,0.01 & 4.53\,$\pm$\,0.03 & 0.984 & 57.9\,$\pm$\,6.9 & 24.5 \\
Rect-Fus & 24.88 & 86.94\,$\pm$\,0.16 & 99.05\,$\pm$\,0.27 & 87.67\,$\pm$\,0.30 & 7.39\,$\pm$\,0.13 & 4.93\,$\pm$\,0.11 & 5.51\,$\pm$\,0.08 & 0.984 & 65.1\,$\pm$\,0.9 & 25.6 \\
U-Net-Fus & 49.73 & 86.54\,$\pm$\,1.38 & 99.13\,$\pm$\,0.33 & 87.20\,$\pm$\,1.15 & 7.34\,$\pm$\,0.03 & 4.83\,$\pm$\,0.14 & 5.52\,$\pm$\,0.10 & 0.983 & 0.044 & 36.4 \\
\midrule\multicolumn{11}{l}{\emph{Ablation of Pixel with receive summation after the SR network, same parameters}}\\
Pixel-Late & 0.47 & 84.74\,$\pm$\,2.21 & 98.44\,$\pm$\,0.29 & 85.89\,$\pm$\,2.05 & 7.44\,$\pm$\,0.09 & 5.63\,$\pm$\,0.08 & 4.86\,$\pm$\,0.07 & 0.982 & \textbf{69.2\,$\pm$\,9.4} & 355.1 \\
\bottomrule
\end{tabular}}
\end{table*}

%% file: generated/table_invivo.tex
\begin{table}[!t]
\centering
\caption{\textbf{Rat brain ULM without retraining.} RS denotes radial symmetry. Localization and track counts are in thousands. Length is the median in frames. FRC$_K$ averages the crossing wavelength over \ivMatchedRepeats{} random splits of \ivMatchedTracks{} tracks. Visited gives the fraction of occupied pixels. Learned results are means over three seeds.}
\label{tab:invivo}
\setlength{\tabcolsep}{2.6pt}
\resizebox{\linewidth}{!}{%
\begin{tabular}{lcccccc}
\toprule
Method & Loc. & Tracks & Length & FRC [\si{\micro m}] & FRC$_K$ [\si{\micro m}] & Visited [\%]\\
\midrule
DAS + RS & 497 & 14.5 & 25 & 42.4 & 52.7 & 13.4 \\
\midrule
Rect & 432 & 14.5 & 23 & 38.4 & 43.3 & 14.0 \\
Pixel & 462 & 16.5 & 23 & 37.0 & 44.6 & 14.5 \\
Pixel-Img & 492 & 17.7 & 23 & 36.4 & 45.6 & 15.7 \\
U-Net-Img & 204 & 8.1 & 21 & 37.3 & 39.1 & 7.3 \\
Rect-Coh & 340 & 12.8 & 22 & 38.6 & 43.2 & 11.5 \\
Pixel-Coh & 471 & 18.6 & 21 & 36.6 & 44.5 & 15.5 \\
Rect-Fus & 256 & 8.7 & 23 & 40.0 & 40.3 & 7.8 \\
U-Net-Fus & 432 & 13.7 & 24 & 38.8 & 41.4 & 12.8 \\
\bottomrule
\end{tabular}}
\end{table}

%% file: generated/table_bmode_benchmark.tex
\begin{table*}[t]
\centering
\caption{\textbf{Single plane-wave B-mode imaging across held-out sites.} Bold marks the best site-averaged fidelity to the all-angle compound. PSNR, gain deviation from rectangular DAS and contrast are in dB. Lateral speckle size and point widths are in mm. Time is median latency in ms per frame. $^\dagger$Filter widths were tuned on training sites.}
\label{tab:bmode}
\setlength{\tabcolsep}{2.2pt}
\resizebox{0.8\linewidth}{!}{%
\begin{tabular}{lccc|cc|cccc|c}
\toprule
& \multicolumn{3}{c|}{Mean over sites} & & & \multicolumn{4}{c|}{PICMUS phantoms} & \\
Method & $\ell_1^{\log}$\,$\downarrow$ & NCC\,$\uparrow$ & PSNR\,$\uparrow$ & Speckle$_\text{lat}$ & Gain & Contrast & gCNR & FWHM$_\text{ax}$ & FWHM$_\text{lat}$ & Time \\
\midrule
\multicolumn{11}{l}{\emph{Non-learned beamforming}}\\
DAS, rectangular & 0.392 & 0.922 & 30.6 & 0.81 & 0.00 & 6.6 & 0.773 & 0.57 & 0.80 & 117 \\
DAS, Tukey 25\% & 0.395 & 0.920 & 30.4 & 0.89 & 0.34 & 7.5 & 0.818 & 0.58 & 0.88 & -- \\
DAS, Hann & 0.444 & 0.893 & 28.9 & 1.23 & 0.87 & 8.3 & 0.837 & 0.58 & 1.26 & -- \\
Coherence factor (Tukey) & 0.512 & 0.745 & 30.8 & 0.65 & 5.77 & 7.2 & 0.801 & 0.49 & 0.52 & -- \\
Minimum variance & 0.568 & 0.787 & 26.5 & 1.02 & 4.67 & 5.9 & 0.731 & 0.59 & 0.34 & -- \\
F-DMAS & 0.523 & 0.801 & 29.8 & 0.60 & 3.02 & 5.3 & 0.697 & 0.52 & 0.58 & -- \\
\midrule
\multicolumn{11}{l}{\emph{Non-learned post-processing}}\\
DAS + Gaussian despeckling$^\dagger$ & 0.368 & 0.922 & 30.4 & 1.27 & 0.76 & 10.4 & 0.902 & 0.57 & 0.88 & -- \\
\midrule
\multicolumn{11}{l}{\emph{Learned apodization}}\\
Per-pixel apod. & 0.384 & 0.921 & \textbf{30.8} & 0.81 & 0.52 & 6.7 & 0.774 & 0.52 & 0.80 & 177 \\
Per-pixel apod., gain-norm. & 0.392 & 0.922 & 30.6 & 0.82 & 0.08 & 6.6 & 0.772 & 0.57 & 0.81 & -- \\
U-Net apod. & 0.401 & 0.914 & 30.4 & 0.82 & 1.25 & 6.1 & 0.755 & 0.52 & 0.79 & -- \\
U-Net apod., gain-norm. & 0.409 & 0.900 & 29.5 & 0.83 & 0.62 & 5.8 & 0.742 & 0.55 & 0.94 & -- \\
\midrule
\multicolumn{11}{l}{\emph{Learned post-processing}}\\
DAS + learned enhancement & \textbf{0.355} & \textbf{0.924} & 30.5 & 1.30 & 1.11 & 11.9 & 0.948 & 0.58 & 0.95 & -- \\
\midrule
All-angle compound (target) & 0 & 1 & -- & 0.80 & -- & 11.6 & 0.922 & 0.57 & 0.71 & -- \\
\bottomrule
\end{tabular}}
\end{table*}

%% file: generated/table_journal_sites.tex
\begin{table}[ht]
\centering
\caption{\textbf{B-mode fidelity to the all-angle compound} by held-out site (acquisition counts in parentheses). Negative error differences and positive NCC differences favor the first method in each difference. Per-pixel differences use the displayed site means. Enhancement differences use unrounded means.}
\label{tab:bmode_loso_sites}
\resizebox{\linewidth}{!}{%
\begin{tabular}{l*{8}{c}}
\toprule
Method & PICMUS (4) & JHU (11) & MICCAI (13) & INS (7) & MYO (5) & UFL (4) & OSL (2) & TSH (1) \\
\midrule
\multicolumn{9}{l}{\emph{Absolute natural-log error}}\\
DAS rectangular & 0.390 & 0.524 & 0.438 & 0.444 & 0.400 & 0.355 & 0.352 & 0.233 \\
Per-pixel apod. & 0.379 & 0.523 & 0.442 & 0.442 & 0.380 & 0.336 & 0.347 & 0.227 \\
Per-pixel apod., gain-norm. & 0.389 & 0.525 & 0.439 & 0.444 & 0.399 & 0.355 & 0.351 & 0.230 \\
U-Net apod. & 0.372 & 0.519 & 0.490 & 0.460 & 0.402 & 0.344 & 0.375 & 0.248 \\
U-Net apod., gain-norm. & 0.391 & 0.521 & 0.468 & 0.489 & 0.400 & 0.373 & 0.367 & 0.264 \\
\addlinespace
DAS + Gaussian & 0.368 & 0.478 & 0.400 & 0.410 & 0.363 & 0.324 & 0.352 & 0.246 \\
DAS + learned enhancement & 0.356 & 0.462 & 0.410 & 0.380 & 0.337 & 0.307 & 0.342 & 0.250 \\
\addlinespace
Per-pixel minus rectangular DAS & $-0.011$ & $-0.001$ & $+0.004$ & $-0.002$ & $-0.020$ & $-0.019$ & $-0.005$ & $-0.006$ \\
Enhancement minus Gaussian & $-0.0118$ & $-0.0165$ & $+0.0105$ & $-0.0302$ & $-0.0267$ & $-0.0179$ & $-0.0103$ & $+0.0044$ \\
\midrule
\multicolumn{9}{l}{\emph{NCC}}\\
DAS rectangular & 0.922 & 0.854 & 0.928 & 0.908 & 0.921 & 0.942 & 0.931 & 0.972 \\
Per-pixel apod. & 0.913 & 0.848 & 0.927 & 0.910 & 0.927 & 0.942 & 0.938 & 0.967 \\
Per-pixel apod., gain-norm. & 0.922 & 0.853 & 0.928 & 0.908 & 0.921 & 0.942 & 0.932 & 0.972 \\
U-Net apod. & 0.915 & 0.850 & 0.900 & 0.899 & 0.922 & 0.939 & 0.921 & 0.965 \\
U-Net apod., gain-norm. & 0.910 & 0.836 & 0.918 & 0.866 & 0.921 & 0.880 & 0.918 & 0.947 \\
\addlinespace
DAS + Gaussian & 0.925 & 0.868 & 0.927 & 0.910 & 0.925 & 0.934 & 0.920 & 0.969 \\
DAS + learned enhancement & 0.925 & 0.870 & 0.923 & 0.915 & 0.927 & 0.939 & 0.929 & 0.968 \\
\addlinespace
Per-pixel minus rectangular DAS & $-0.009$ & $-0.006$ & $-0.001$ & $+0.002$ & $+0.006$ & $0.000$ & $+0.007$ & $-0.005$ \\
Enhancement minus Gaussian & $+0.0004$ & $+0.0021$ & $-0.0032$ & $+0.0051$ & $+0.0014$ & $+0.0047$ & $+0.0087$ & $-0.0012$ \\
\bottomrule
\end{tabular}}
\end{table}

%% file: generated/table_effects.tex
\begin{table}[ht]
\centering
\caption{\textbf{Paired differences after tracking (Pixel minus Rect).} Positive Jaccard differences (percentage points) and negative RMSE differences favor Pixel. The last three columns summarize sequence means.}
\label{tab:effects}
\resizebox{\linewidth}{!}{%
\begin{tabular}{lllrrr rcr}
\toprule
Training & Test & Endpoint & Seed 1 & Seed 2 & Seed 3 & Median & Range & Favor Pixel \\
\midrule
Clean & Clean & Jaccard (pp) & $+0.43$ & $+0.65$ & $+0.96$ & $+0.68$ & $[+0.20, +1.10]$ & 15/15 \\
Clean & Clean & RMSE ($\lambda$) & $-0.00103$ & $-0.00122$ & $-0.00073$ & $-0.00099$ & $[-0.00167, -0.00042]$ & 15/15 \\
Augmented & $-1$ dB & Jaccard (pp) & $+9.96$ & $+12.52$ & $+13.82$ & $+12.34$ & $[+10.04, +14.49]$ & 15/15 \\
Augmented & $-1$ dB & RMSE ($\lambda$) & $-0.03087$ & $-0.02950$ & $-0.02936$ & $-0.02974$ & $[-0.03300, -0.02742]$ & 15/15 \\
Augmented & Clean & Jaccard (pp) & $+0.02$ & $+0.80$ & $+0.70$ & $+0.56$ & $[-0.14, +1.12]$ & 11/15 \\
Augmented & Clean & RMSE ($\lambda$) & $-0.00424$ & $-0.00352$ & $-0.00358$ & $-0.00395$ & $[-0.00709, -0.00120]$ & 15/15 \\
\bottomrule
\end{tabular}}
\end{table}

%% file: generated/pala_latency.tex
\begin{center}
\small
\begin{tabular}{lrrrr}
\toprule
& \multicolumn{2}{c}{Frame time [ms]} & \multicolumn{2}{c}{Paired with RF-ULM ($R=8$)}\\
\cmidrule(lr){2-3}\cmidrule(lr){4-5}
Method & Median & 25th--75th percentiles & Median difference [ms] & Faster frames\\
\midrule
RF-ULM ($R=8$) & 26.0 & 22.7--45.2 & -- & --\\
DAS + radial symmetry & 24.7 & 24.6--24.8 & $-0.7$ & 32/60\\
Rect & 23.2 & 23.1--23.6 & $-2.5$ & 38/60\\
Pixel & 25.5 & 25.4--26.1 & $-0.5$ & 31/60\\
Pixel-Img & 25.6 & 25.5--25.9 & $-0.1$ & 30/60\\
U-Net-Img & 33.9 & 33.6--34.4 & $+8.2$ & 22/60\\
Rect-Coh & 23.2 & 23.1--23.7 & $-2.6$ & 37/60\\
Pixel-Coh & 24.5 & 24.3--24.6 & $-1.0$ & 35/60\\
Rect-Fus & 25.6 & 25.4--26.3 & $+0.4$ & 28/60\\
U-Net-Fus & 36.4 & 36.0--36.9 & $+10.5$ & 22/60\\
Pixel-Late & 355.1 & 351.3--373.1 & $+328.9$ & 0/60\\
\bottomrule
\end{tabular}
\end{center}

%% file: generated/table_apod.tex
\begin{table}[t]
\centering
\caption{\textbf{BBR gains over rectangular DAS (dB).} Clean data columns give weight--contribution correlations at bubble ($\rho_\mathrm{b}$) and background ($\rho_\mathrm{bg}$) pixels, gain--CF correlation and effective aperture fraction ($N_\mathrm{eff}$). Values show mean\,$\pm$\,SD across seeds where available.}
\label{tab:apod}
\setlength{\tabcolsep}{4pt}
\footnotesize
\begin{tabular}{lccccccc}
\toprule
Variant & Seeds & BBR clean & BBR \SI{-3}{dB} & $\rho_\text{b}$ & $\rho_\text{bg}$ & Gain--CF & $N_\text{eff}$ \\
\midrule
Pixel & 3 & 6.8\,$\pm$\,0.1 & 5.6\,$\pm$\,0.2 & 0.17\,$\pm$\,0.00 & 0.00\,$\pm$\,0.00 & 0.32\,$\pm$\,0.01 & 0.95\,$\pm$\,0.00 \\
Pixel-Img & 3 & 11.4\,$\pm$\,0.1 & 9.1\,$\pm$\,0.1 & 0.11\,$\pm$\,0.00 & 0.00\,$\pm$\,0.00 & 0.40\,$\pm$\,0.00 & 0.95\,$\pm$\,0.00 \\
U-Net & 1 & 0.6 & -0.7 & -0.01 & 0.00 & -0.12 & 0.94 \\
U-Net-Img & 1 & 8.6 & 6.4 & 0.00 & 0.00 & 0.00 & 0.95 \\
\bottomrule
\end{tabular}
\end{table}

%% file: generated/table_degraded.tex
\begin{table}[t]
\centering
\caption{\textbf{Tracked localization with sparse receive apertures.} BBR refers to rectangular DAS on clean frames. Jaccard (\%) and RMSE ($\lambda/100$) show mean\,$\pm$\,SD across training seeds.}
\label{tab:degraded}
\setlength{\tabcolsep}{3pt}
\footnotesize
\begin{tabular}{cclccccc}
\toprule
& & & & \multicolumn{2}{c}{Clean} & \multicolumn{2}{c}{\SI{-3}{dB}} \\
\cmidrule(lr){5-6}\cmidrule(lr){7-8}
Elements & BBR [dB] & Model & Seeds & Jaccard & RMSE & Jaccard & RMSE \\
\midrule
128 & 34.9 & Rect & 3 & 87.9\,$\pm$\,0.2 & 6.47\,$\pm$\,0.02 & 78.4\,$\pm$\,0.7 & 9.37\,$\pm$\,0.05 \\
 &  & Pixel & 3 & 88.4\,$\pm$\,0.3 & 6.07\,$\pm$\,0.03 & 85.2\,$\pm$\,0.6 & 6.79\,$\pm$\,0.03 \\
\midrule
64 & 27.1 & Rect & 3 & 85.6\,$\pm$\,0.2 & 8.07\,$\pm$\,0.02 & 75.2\,$\pm$\,0.6 & 9.92\,$\pm$\,0.03 \\
 &  & Pixel & 3 & 87.6\,$\pm$\,0.1 & 6.59\,$\pm$\,0.03 & 82.6\,$\pm$\,0.2 & 7.49\,$\pm$\,0.05 \\
\midrule
32 & 22.1 & Rect & 3 & 77.2\,$\pm$\,0.2 & 9.86\,$\pm$\,0.02 & 59.9\,$\pm$\,0.4 & 12.16\,$\pm$\,0.02 \\
 &  & Pixel & 3 & 85.9\,$\pm$\,0.4 & 7.89\,$\pm$\,0.03 & 74.3\,$\pm$\,0.7 & 9.79\,$\pm$\,0.04 \\
\bottomrule
\end{tabular}
\end{table}

%% file: generated/table_gainnorm.tex
\begin{table}[t]
\centering
\caption{\textbf{Effect of constraining receive gain on tracked localization.} Jaccard (\%) and RMSE ($\lambda/100$) show mean\,$\pm$\,SD across 3 training seeds.}
\label{tab:gainnorm}
\setlength{\tabcolsep}{3pt}
\footnotesize
\begin{tabular}{lcccccc}
\toprule
& \multicolumn{2}{c}{Clean} & \multicolumn{2}{c}{\SI{-3}{dB}} & \multicolumn{2}{c}{\SI{-1}{dB}} \\
\cmidrule(lr){2-3}\cmidrule(lr){4-5}\cmidrule(lr){6-7}
Model & Jaccard & RMSE & Jaccard & RMSE & Jaccard & RMSE \\
\midrule
Rect & 87.9\,$\pm$\,0.2 & 6.47\,$\pm$\,0.02 & 78.4\,$\pm$\,0.7 & 9.37\,$\pm$\,0.05 & 69.0\,$\pm$\,1.3 & 10.21\,$\pm$\,0.06 \\
Pixel & 88.4\,$\pm$\,0.3 & 6.07\,$\pm$\,0.03 & 85.2\,$\pm$\,0.6 & 6.79\,$\pm$\,0.03 & 81.2\,$\pm$\,0.9 & 7.20\,$\pm$\,0.04 \\
Pixel, gain-norm. & 87.7\,$\pm$\,0.1 & 6.35\,$\pm$\,0.01 & 81.8\,$\pm$\,0.5 & 7.72\,$\pm$\,0.01 & 74.7\,$\pm$\,0.9 & 8.32\,$\pm$\,0.02 \\
\bottomrule
\end{tabular}
\end{table}

%% file: generated/table_analytic.tex
\begin{table}[t]
\centering
\caption{\textbf{Tracked Jaccard (\%) and RMSE ($\lambda/100$) by receive aperture and clutter level.} Rectangular DAS at $F=1.9$ corresponds to radial symmetry in the tracked localization benchmark (Table~III of the article).}
\label{tab:analytic}
\small
\setlength{\tabcolsep}{3pt}
\begin{tabular}{lcccccc}
\toprule
& \multicolumn{2}{c}{Clean} & \multicolumn{2}{c}{\SI{-3}{dB}} & \multicolumn{2}{c}{\SI{-1}{dB}}\\
\cmidrule(lr){2-3}\cmidrule(lr){4-5}\cmidrule(lr){6-7}
Aperture & Jaccard & RMSE & Jaccard & RMSE & Jaccard & RMSE\\
\midrule
\multicolumn{7}{l}{\emph{Receive apodization at $F=1.9$}}\\
Rectangular & 63.7 & 9.9 & 56.2 & 13.4 & 49.5 & 14.2\\
Tukey 25\,\% & 63.0 & 10.4 & 52.2 & 14.1 & 44.3 & 14.7\\
Hann & 54.5 & 13.8 & 29.6 & 16.1 & 22.0 & 16.4\\
Rectangular + CF & 56.8 & 12.0 & 56.1 & 13.9 & 52.3 & 14.4\\
Hann + CF & 53.1 & 12.2 & 44.1 & 15.2 & 37.0 & 15.6\\
\midrule\multicolumn{7}{l}{\emph{Other F-numbers}}\\
Rectangular, $F=0.5$ & 66.1 & 12.8 & -- & -- & 57.1 & 14.5\\
Rectangular, $F=0.75$ & 65.3 & 9.7 & -- & -- & 61.4 & 12.8\\
Rectangular, $F=1.0$ & 64.6 & 9.0 & 63.6 & 11.9 & 60.2 & 12.6\\
Rectangular, $F=1.5$ & 63.9 & 9.5 & -- & -- & 55.3 & 13.3\\
Rectangular, $F=2.5$ & 63.4 & 11.7 & -- & -- & 36.3 & 15.4\\
Hann, $F=1.0$ & 64.1 & 9.7 & -- & -- & 48.0 & 14.4\\
Hann, $F=1.5$ & 61.1 & 12.0 & -- & -- & 32.6 & 15.7\\
Hann, $F=2.5$ & 42.6 & 15.2 & -- & -- & 12.5 & 16.9\\
Rectangular + CF, $F=1.0$ & 56.0 & 14.6 & -- & -- & 49.7 & 15.7\\
Rectangular + CF, $F=1.5$ & 57.2 & 12.2 & -- & -- & 54.2 & 14.1\\
Rectangular + CF, $F=2.5$ & 55.3 & 12.1 & -- & -- & 43.7 & 15.2\\
\midrule\multicolumn{7}{l}{\emph{Learned localizer, trained with clutter (mean of three seeds)}}\\
Rect, $F=1.9$ & 87.9 & 6.5 & 78.4 & 9.4 & 69.0 & 10.2\\
Pixel, $F=1.9$ & 88.4 & 6.1 & 85.2 & 6.8 & 81.2 & 7.2\\
Rect, $F=1.0$ & 88.3 & 6.7 & 84.2 & 8.6 & 80.6 & 9.2\\
Pixel, $F=1.0$ & 88.5 & 6.4 & 86.1 & 7.3 & 83.3 & 7.8\\
\bottomrule
\end{tabular}
\end{table}